\documentclass[a4paper,fleqn]{cas-dc}

\usepackage[numbers,sort&compress]{natbib}
\usepackage{amsmath,amssymb,booktabs,graphicx,xcolor,multirow,adjustbox,microtype,listings,catchfile}

\makeatletter\let\origparagraph\paragraph\renewcommand\paragraph[1]{\origparagraph{#1.}}\makeatother
\begin{document}
\let\WriteBookmarks\relax
\def\floatpagepagefraction{1}
\def\textpagefraction{.001}

\shorttitle{Difficulty Is Not Capability: specialist--VLM fusion}
\shortauthors{V.-C. Miclea et al.}

\title[mode = title]{Difficulty Is Not Capability: A Systematic Study of Specialist--VLM Fusion under
Accuracy--Cost Constraints}

\author[1]{Vlad-Cristian Miclea}[orcid=0000-0002-5781-5433]
\cormark[1]
\ead{Vlad.Miclea@cs.utcluj.ro}
\author[1]{Anca Chetan}
\author[2]{Paul Pop}
\author[2]{Patric Fulop}
\author[1]{Sergiu Nedevschi}
\affiliation[1]{organization={Computer Science Department, Technical University of Cluj-Napoca},
                city={Cluj-Napoca},
                country={Romania}}
\affiliation[2]{organization={Neurolabs},
                city={London},
                country={United Kingdom}}

\cortext[1]{Corresponding author}

\begin{abstract}
Combining specialised perceptual models with generative vision--language models (VLMs) can exploit complementary visual capabilities. However, difficulty for one model does not necessarily indicate that another can provide a useful or cost-effective alternative. We analyse heterogeneous fusion through a common correction--breakage framework that separates complementary competence, harmful overrides and inference cost. This framework guides a systematic study of four connected decisions: when to fuse, what information to transfer, how to decompose the task, and how much reasoning to allocate. Our evaluation spans six visual capability types and five VLMs, using strong inexpensive references, paired comparisons, held-out operating points and measured costs. In recognition, confidence-based deferral rarely outperforms fusion with a second encoder. Substantial gains are nevertheless possible when the VLM combines high conditional competence with low breakage, albeit at considerably higher cost. Transferring specialist information improves fusion primarily by suppressing harmful overrides rather than increasing correction, with benefits that depend on the model and task. Role decomposition is particularly effective when semantic interpretation and perceptual execution require complementary capabilities, gaining 24--34 gIoU points over the re-ranked specialist pipeline in reasoning segmentation when the VLM rewrites the query from the image or localises the target itself. Additional reasoning can substantially improve compositional verification, but its benefits vary across models and visual capabilities. Together, these findings show that complementary capabilities alone do not guarantee effective fusion. Their utility depends on how models are selected, informed, assigned roles and allocated computation. We derive empirically grounded design guidelines and release reproducible evaluation outputs.
\end{abstract}


\maketitle

\section{Introduction}\label{sec:intro}

Visual systems increasingly pair inexpensive \emph{perceptual specialists} with more costly generative vision--language models (VLMs). Specialists are characterised by what they do rather than how they are built: each is dedicated to a particular perceptual operation---a frozen encoder such as DINOv3~\cite{simeoni2026dinov3} or SigLIP~2~\cite{tschannen2025siglip2} recognising a category, an OCR reader, a depth estimator~\cite{bochkovskii2025depthpro,yang2024dav2}, or a detector and segmenter~\cite{liu2024groundingdino,ravi2025sam2} locating an object---and is usually reliable within it. VLMs such as Qwen3-VL~\cite{qwen3vl2025} and Gemini~\cite{gemini25_2025,gemini31card} instead answer flexible visual and textual instructions, and may contribute semantic knowledge or reasoning that a specialist lacks. Combining the two is therefore appealing, but the question is not simply which model is more accurate: it is when and how their combination is worth its cost.

A common solution, drawn from model cascades, learning to defer and dynamic classifier selection \cite{mozannar2020consistent,jitkrittum2023when,cruz2018dynamic}, sends the specialist's least-confident inputs to the second model. This is sensible if the second model is reliably better on those inputs. In a heterogeneous system, however, difficulty for one model does not establish competence of the other. The specialist may be uncertain on an image that neither model recognises, or confident on a query whose semantics it misinterprets. Even when the VLM can correct some of the specialist's errors, it may also overturn correct decisions. The cost of the additional inference further changes the value of the collaboration.

\begin{figure*}[tbp]
\centering
\includegraphics[width=\textwidth]{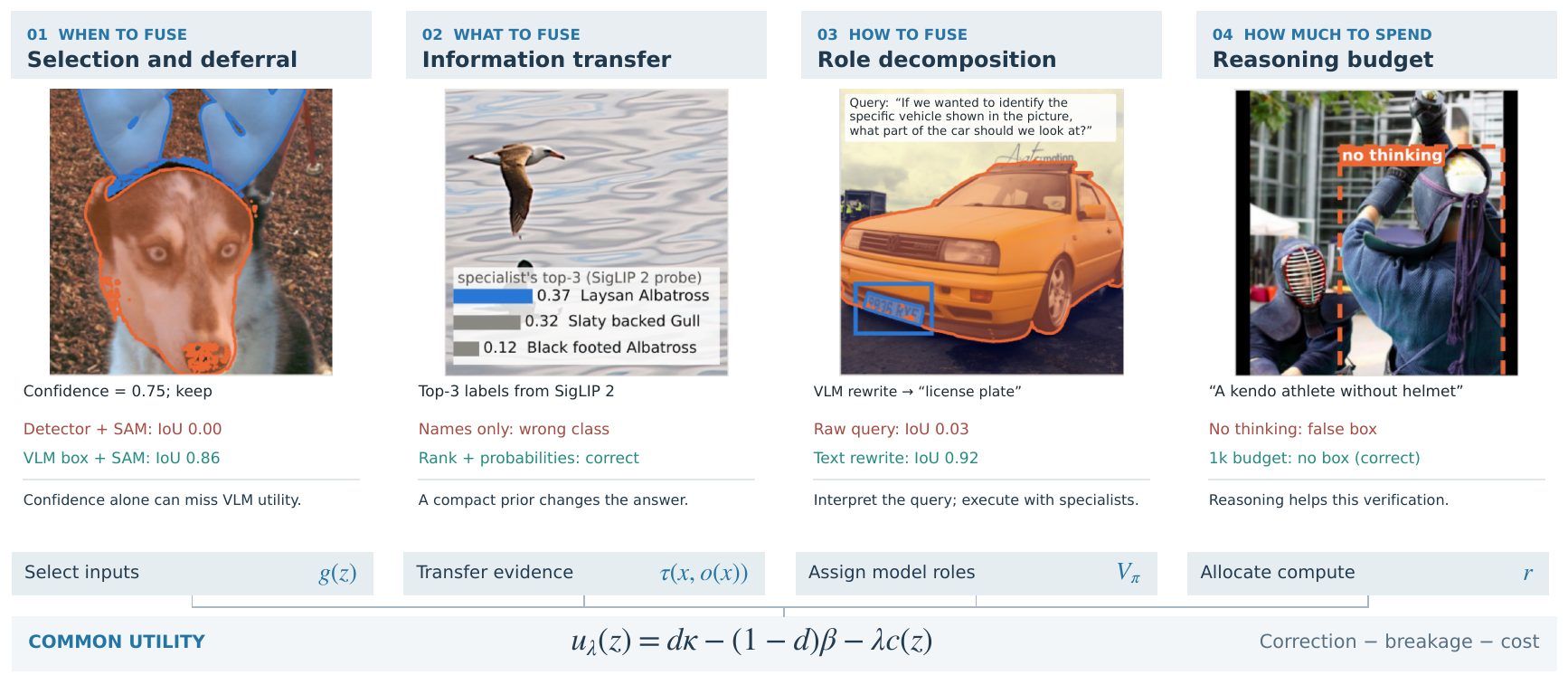}
\caption{Four fusion decisions, illustrated with real study inputs and their actual model outputs (orange: specialist pipeline; blue: with the VLM). Selection: a confident but incorrect Grounding DINO~\cite{liu2024groundingdino} prediction misses a useful VLM call. Information transfer: ranking and probabilities turn a wrong names-only recognition answer into the correct one. Role decomposition: a text rewrite of the ReasonSeg query lets the detector and segmenter locate the intended object. Reasoning: a 1k-token budget prevents a false box for a negated description. The common lower band links each decision to its controlled variable: selection gate $g$, prompt $\tau$, assisted pipeline $V_\pi$, and reasoning budget $r$. Their effects are assessed through correction, breakage and incremental cost (binary correctness and uniform weights shown; Section~\ref{sec:decomp}). The examples illustrate observed mechanisms, not universal rules. Images: ReasonSeg (selection, role decomposition), CUB-200-2011 (information transfer) and D$^3$ (reasoning) benchmarks.}
\label{fig:overview}
\end{figure*}

\textbf{Our thesis is that difficulty alone is insufficient to determine fusion utility.} We examine fusion through a common correction--breakage framework (Section~\ref{sec:decomp}): the expected gain depends on the specialist's probability of error, the VLM's competence on those errors, and its tendency to break correct specialist answers. The gain must be weighed against inference cost. This decomposition connects four decisions that a conventional confidence threshold leaves unresolved (Figure~\ref{fig:overview}): which inputs to defer, what information to transfer, which roles each model should execute, and how much reasoning to allocate.

We test this framework on six capability types---fine-grained recognition, text-defined product recognition, geometry, reasoning segmentation, described-object grounding and object existence---with five VLMs and task-specific visual specialists. Table~\ref{tab:setup} lists the benchmarks, specialists and metrics, and Supplementary Figure~S2 shows one example of each capability type. Paired comparisons, held-out operating points and measured inference costs are used throughout. Importantly, adding a VLM must also be compared with the strongest available inexpensive alternative. Figure~\ref{fig:results-map} summarises the resulting evidence. Rather than propose a new architecture, we ask four connected research questions:

\begin{figure*}[tbp]
\centering
\includegraphics[width=\textwidth]{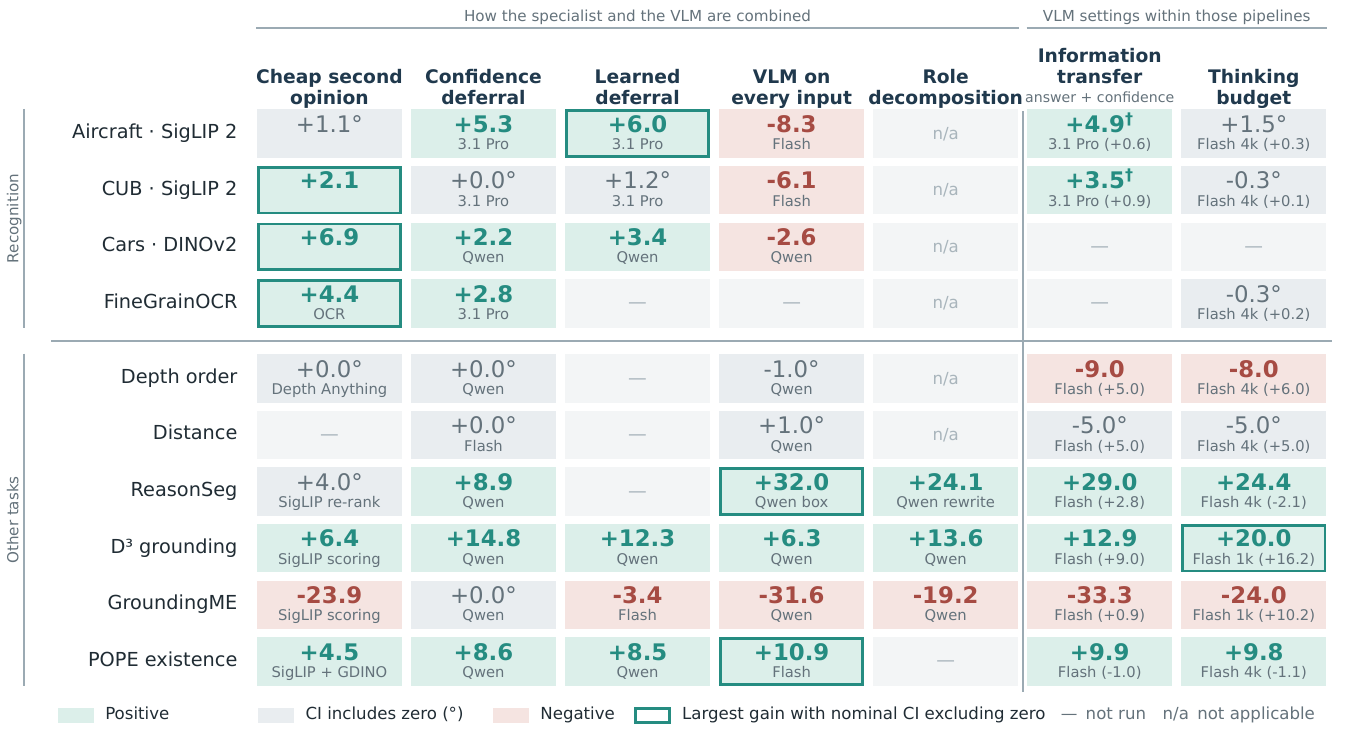}
\caption{Results at a glance. Each cell is the gain, in points of the task metric, of deploying that option over a reference cheap pipeline (recognition, above the horizontal line: the specialist alone; other tasks: the best cheap specialist pipeline), with the VLM that achieves it (grey text; best by point estimate). The first column is the cheap alternative, two cheap models fused, against the better of the two alone. Green: gain; red: loss; grey with $^\circ$: the 95\% interval includes zero. Outlined: the largest gain of its row whose nominal (unadjusted) 95\% interval excludes zero, none where no option qualifies; it is not a simultaneous test across the options and marks score only, not the best accuracy--cost trade-off (Sections~\ref{sec:budget-frontier} and~\ref{sec:guidelines}). Right of the vertical line, two settings of the VLM within the same pipelines; in brackets, the change from the same pipeline without the setting. Information transfer reports one configuration fixed in advance, the specialist's answer with its confidence; the answer alone is compared in Supplementary Table~S6. $^\dagger$: recognition cells from the hand-off study, run on its own SigLIP~2 heads, whose specialist differs from the rest of the row; not ranked. ``--'': not run; n/a: not applicable by design. Column definitions and caveats: Section~\ref{sec:coverage}.}
\label{fig:results-map}
\end{figure*}

\begin{itemize}
\item \textbf{Selection:} can a gate identify where complementary competence outweighs harmful overrides? (Section~\ref{sec:selection}).
\item \textbf{Information transfer:} does passing specialist information improve correction or reduce breakage? (Section~\ref{sec:information}).
\item \textbf{Decomposition:} when is assigning distinct subproblems better than selecting one model for the entire input? (Section~\ref{sec:decomposition}).
\item \textbf{Reasoning:} when does additional computation justify its cost? (Section~\ref{sec:budget}).
\end{itemize}

The central empirical finding is that complementary competence alone is not enough: a VLM may fix many specialist errors yet still reduce net accuracy. On recognition, deferring the specialist's least-confident inputs rarely beats a second cheap encoder: Gemini~2.5 Flash and the open VLMs fix 24--58\% of the specialist's errors there but break too many correct answers, and the tested learned routers and planner do not recover the oracle headroom. The exception follows the same accounting: on aircraft, Gemini~3.1 Pro fixes 72\% of the errors it receives and breaks 12\% of the correct answers, and deferring to it beats the cheap fusion by about 4 points, at roughly 300 times its cost. Transferring the specialist's ranking and confidence improves the balance mainly by suppressing harmful overrides, not by adding corrections. Where the VLM supplies a missing operation, decomposition pays: on reasoning segmentation, letting it interpret every query from the image, rewriting it for the detector or localising the target itself, gains 24--34 gIoU points (text-only rewriting alone: 15--21), while confidence routing is no better than random. A reasoning budget pays off most clearly for verifying compositional descriptions with Gemini~2.5 Flash, but this benefit does not carry over to the other VLMs tested. Whether selecting, decomposing or allocating more reasoning is worthwhile thus depends on which operation improves and on its cost.

The individual ingredients have precedents in task-level routing \cite{cooper2025rethinking}, visual tool use \cite{visprog2023,adatoolerv2025}, post-hoc correction \cite{liu2025poc} and reasoning segmentation \cite{sam3_2025,segdep2026}. Our contribution is their controlled analysis through a single framework: separating corrections from harmful overrides, testing whether complementarity can be exploited, and assessing its cost. We derive conditional guidelines from these measurements and release cached predictions and scripts so that the analysis can be repeated as models change.

\section{Related work}\label{sec:related}

\paragraph{Dynamic selection and decision-level fusion} Combining classifiers at the decision level has a long
history \cite{kittler1998combining}. Dynamic classifier and ensemble selection choose, for each
input, the classifier(s) whose estimated \emph{competence} in the input's neighbourhood is highest
\cite{woods1997combination,ko2008dynamic}. A review finds that dynamic selection helps on some problems and not others, and that
competence can itself be learned by a meta-classifier, including meta-learned approximations of the oracle
selector \cite{cruz2018dynamic,cruz2017metadesoracle}. Cost-aware variants select which
ensemble members to query under a budget \cite{birman2022costeffective}. Our selection axis is a dynamic selection problem with two very different members---a
discriminative specialist and a generative VLM---and our learned routers are meta-learned competence estimators in
this sense. Closest to this axis, Cai et al.~\cite{cai2026defer} start from the same observation that low specialist
confidence does not tell whether the VLM will be better. They learn a router that estimates, per input, the
probabilities that replacing the specialist's answer with the VLM's fixes an error or causes one, over 16
specialist--VLM pairs on four tasks. At thresholds chosen on validation data, their router beats both models alone in
10 of the 16 pairs. Their question is how to learn an effective deferral policy. Ours is when deferral is the right
fusion mechanism at all, whether its potential gain can be exploited, and when transferring information or decomposing
the task is the better accuracy--cost trade-off. Our study therefore compares every fusion with the strongest available inexpensive alternative, including
specialist-only fusion (a second encoder, an OCR reader) where applicable, not only with the two models alone, and treats selection as one of four
decisions, alongside what the specialist hands over, how the task is divided and how much the VLM reasons.

\paragraph{Complementarity, diversity and conditional competence} Classical studies of multiple classifier systems
have investigated the relationship between classifier diversity, error complementarity and ensemble performance
\cite{shipp2002relationships,windeatt2005diversity}: complementary errors are necessary for a combination to help,
but do not by themselves guarantee a gain. Dynamic selection further asks whether complementary competence can be
identified at inference time, including through meta-learned approximations of oracle selection
\cite{cruz2017metadesoracle}. We revisit these questions in an asymmetric setting, where a discriminative visual
specialist and a generative VLM differ substantially in cost, representation and mode of prediction. Besides
selecting between them, we examine how transferring information from one to the other changes the second model's
conditional error behaviour---which of the specialist's errors it corrects and which of its correct decisions it
breaks---and how task decomposition and reasoning budgets change the resulting utility.

\paragraph{Cascades, learning to defer and routing} Learning to defer trains a classifier to hand inputs to a human or
model expert \cite{mozannar2020consistent}, with multi-expert extensions and guarantees \cite{mao2025mastering}.
Model cascades usually defer on the first model's confidence. Jitkrittum et al.~\cite{jitkrittum2023when} show that confidence-based
deferral is suboptimal when the downstream model is a specialist, when labels are noisy, or under distribution
shift---a theoretical counterpart of our empirical finding. For vision, CascadeVLM sends uncertain fine-grained inputs from a CLIP
model to a large VLM \cite{wei2024cascadevlm}, and Cooper et al.~\cite{cooper2025rethinking} find that models without a language
model are better at object and scene recognition while LLM-based VLMs help on reasoning tasks, routing each task to the
better family. Previous studies have evaluated multimodal large language models on reasoning \cite{yang2025mminstructeval},
perception and grounding tasks \cite{sun2026structuresynergy}. Here, we focus on their interaction with specialised
visual models and explicitly account for inference cost. We extend this line from a single deferral threshold to four
fusion decisions, and from recognition to six capability types, under one protocol.

\paragraph{What a specialist passes to a multimodal model} Post-hoc correction lets a large multimodal model re-rank
an expert's top predictions, with confidences and few-shot examples \cite{liu2025poc}. Multimodal models are known to
under-use their own visual representations: linear probes on their features outperform their generative answers on
fine-grained recognition \cite{zhang2024why}, a gap attributed to misalignment between visual features
and category names \cite{he2025finedefics}. We decompose which part of a
specialist's hand-off carries the benefit (ranking, probabilities, calibration, richer evidence) and connect the
answer to this readout gap.

\paragraph{Tool use and task decomposition} Tool-using agents decompose a visual query into calls to specialist models
\cite{visprog2023,vipergpt2023,adatoolerv2025}, and reasoning
segmentation is commonly solved by a multimodal model that produces a prompt for a segmentation model
\cite{lisa2024,sam3_2025,segdep2026}. DR$^2$Seg \cite{dr2seg2026} makes the split
explicit, decomposing the task into multimodal reasoning followed by referring segmentation. Grounding experts guided by a VLM address targets that are
absent from the image \cite{zhu2026vge}. We do not propose an agent. We compare fixed decompositions against
deferral and monolithic VLMs under matched costs, and measure how much of a decomposition's gain comes from the query text alone, and how much of that
requires a capable language model.

\paragraph{Reasoning compute and perception} Longer multimodal reasoning can amplify hallucination and weaken visual
grounding \cite{xu2025morethinking}. Recent work learns per input when extra reasoning will help \cite{lin2026whentothink}. We treat the
reasoning budget as one fusion axis among four and measure its marginal utility over the strongest available
specialist. It paid most clearly for verifying compositional descriptions with one VLM, and added little elsewhere,
geometry included.

\section{An analytical framework for fusion}\label{sec:framework}

\subsection{Difficulty, competence and fusion utility}\label{sec:decomp}

Let $x$ denote an image or image--query pair with ground truth $y(x)$, and let $o(x)$ be the specialist's output: its prediction together with any ranking, probabilities or scores it produces. The specialist's per-input score is $S(x)=m(o(x),y(x))\in[0,1]$, where $m$ is the task's per-input metric (correctness, IoU or per-query score) applied to the prediction in $o(x)$. $V(x)\in[0,1]$ is the corresponding score of an alternative VLM-assisted pipeline. Let $z$ denote the information available to the gate before calling the VLM, such as specialist confidence, candidate rankings, embeddings or query features. The gate observes the specialist's output, not its score: the correctness of either model is unobserved at inference. A selection gate $g(z)\in\{0,1\}$ keeps the specialist ($g{=}0$) or uses the VLM-assisted pipeline ($g{=}1$), giving the fused score
\begin{equation}
H_g(x)=g(z)\,V(x)+[1-g(z)]\,S(x).\label{eq:fused}
\end{equation}
The gate selects one of the two outputs; it does not average them.

Let $Q$ denote the per-input score of any evaluated policy (e.g.\ $S$, $V$ or $H_g$), $Q_i$ its value on evaluation item $i$, and $w_i$ the metric weight of that item. The task metric aggregates these scores as
\begin{equation}
A(Q)=\mathbb E_w[Q]=\frac{\sum_i w_iQ_i}{\sum_i w_i},\label{eq:metric}
\end{equation}
where $\mathbb E_w$ denotes expectation under the metric-weighted input distribution and $P_w$ probability under the same distribution. We use uniform weights for accuracy and gIoU, and equal total weight for present and absent queries in D$^3$ and GroundingME. The ratio-of-sums cIoU is not used in this decomposition.

The gain of the gated policy over the specialist is given by the first line below. For binary correctness scores, the second line writes it as the probability of correcting a specialist error minus that of overturning a correct answer, both restricted to deferred inputs:
\begin{equation}
\begin{aligned}
\Delta A(g)&=A(H_g)-A(S)=\mathbb E_w[g(z)(V-S)]\\
&=P_w(g{=}1,S{=}0,V{=}1)-P_w(g{=}1,S{=}1,V{=}0).
\end{aligned}\label{eq:gain}
\end{equation}
Thus a policy can correct many errors and still lose accuracy if it also breaks more correct answers.

\textbf{Difficulty is only one part of expected gain.} Eq.~\eqref{eq:gain} is the gain that a particular gate realises. The gain available from calling the VLM on inputs with information $z$, whichever gate is used, is the conditional gain $\delta(z)=\mathbb E_w[V-S\mid z]$. Because the gate is a function of $z$, $\mathbb E_w[g(z)(V-S)\mid z]=g(z)\,\delta(z)$, and hence $\Delta A(g)=\mathbb E_w[g(z)\,\delta(z)]$: the gate decides which of the available conditional gains are realised. For binary scores, conditioning on whether the specialist is wrong gives
\begin{equation}
\delta(z)=\mathbb E_w[V-S\mid z]=d(z)\kappa(z)-(1-d(z))\beta(z),\label{eq:dk}
\end{equation}
where $d(z)=P_w(S{=}0\mid z)$ is specialist difficulty, $\kappa(z)=P_w(V{=}1\mid S{=}0,z)$ is conditional competence, and $\beta(z)=P_w(V{=}0\mid S{=}1,z)$ is breakage. These probabilities use the metric-weighted distribution. The two rates $\kappa$ and $\beta$ refer to different populations. The products in Eq.~\eqref{eq:dk} put them on the same scale. Conditional competence is an empirical indicator of complementarity, not an independent definition of capability.

Let $c$ be the incremental cost, in dollars per input, of executing the alternative after the specialist, and let the cost multiplier $\lambda\geq0$ convert dollars into units of the metric. The utility of a gating policy is
\begin{equation}
 U_\lambda(g)=\mathbb E_w[g(z)(V-S)]-\lambda\,\mathbb E[g(z)\,c].\label{eq:utility}
\end{equation}
The cost expectation is unweighted, reflecting actual expenditure. For binary correctness and uniform metric weights, with $c(z)=\mathbb E[c\mid z]$, the conditional utility of calling the alternative pipeline on inputs with information $z$ is
\begin{equation}
\boxed{u_\lambda(z)=\underbrace{d\kappa}_{\text{correction}}-\underbrace{(1-d)\beta}_{\text{breakage}}-\underbrace{\lambda c(z)}_{\text{cost}}.}\label{eq:cond-utility}
\end{equation}
Uppercase $U_\lambda(g)$ is the population-level utility of a gating policy; lowercase $u_\lambda(z)$ is the conditional utility of a single call. By the law of total expectation, under these conditions $U_\lambda(g)=\mathbb E[g(z)\,u_\lambda(z)]$: a policy's utility accumulates the conditional utilities of the calls it makes.
\begin{figure*}[tbp]
\centering
\includegraphics[width=.9\textwidth,trim=0 91.3bp 0 0,clip]{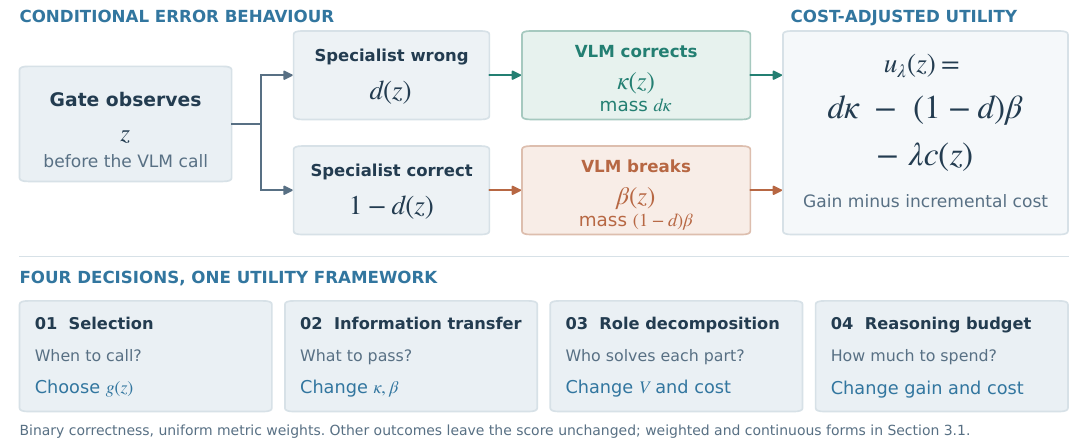}% top 57%: the anatomy (make_editorial_figures.py)
\caption{Anatomy of fusion utility. The gate observes $z$ before the VLM call. For binary correctness and uniform weights, the specialist's error probability $d$ weights the conditional correction rate $\kappa$, while $1-d$ weights the breakage rate $\beta$. Incremental cost is penalised by $\lambda$. The four decisions in Figure~\ref{fig:overview} act on the gate, assisted pipeline or computation. This is an analytical diagram, not a proposed algorithm.}
\label{fig:utility-anatomy}
\end{figure*}
Figure~\ref{fig:utility-anatomy} illustrates Eq.~\eqref{eq:cond-utility}.
If $u_\lambda$ were known, the gate
\begin{equation}
g^*_\lambda(z)=\mathbf 1[u_\lambda(z)>0]\label{eq:optgate}
\end{equation}
would maximise $U_\lambda$ among all unconstrained gates that observe $z$, since it makes exactly the calls with positive conditional utility. Under a budget on VLM calls, the inputs with the largest positive $u_\lambda$ are taken first. This Bayes-optimal rule is a theoretical reference. Since conditional utility is unknown at inference time, practical gates must estimate it from observable information. The learned gates evaluated in Section~\ref{sec:sel-learned} approximate the conditional gain by predicting $V-S$ from $z$. For non-uniform metric weights, the conditional metric term is multiplied by $\mathbb E[w\mid z]/\mathbb E[w]$ under the ordinary input distribution. Costs of computing the gate or its additional features are included when comparing complete policies (Section~\ref{sec:protocol}).

Confidence primarily estimates $1-d(z)$. It can correlate with $\kappa$ or $\beta$, but does not estimate them explicitly. A confidence threshold is therefore optimal for selection at a given call-rate budget only when its ordering agrees with the ordering of conditional net gain (or utility when penalising cost). Under uniform metric weights, constant $\kappa$, $\beta$ and cost give one such regime.

A retrospective oracle observes both scores and selects positive improvements, achieving $\mathbb E_w[(V-S)^+]$, where $(a)^+=\max(a,0)$ and $(a)^-=\max(-a,0)$, over the available coverage (for binary scores, $P_w(S{=}0,V{=}1)$). At a fixed call-rate budget it selects the largest metric-weighted improvements that fit within the allowed fraction of inputs. The gap to a tested gate quantifies unexploited complementarity within the available outputs, not a proven impossibility of exploiting it. The ceiling-adjusted gain $\Delta A/P(S{=}0)$ in Figure~\ref{fig:uncertainty} measures the net fraction of remaining recognition error recovered.

The same accounting compares any two policies $a,b$ with scores $Q_a,Q_b$, including continuous scores:
\begin{equation}
 A(Q_a)-A(Q_b)=\mathbb E_w[(Q_a-Q_b)^+]-\mathbb E_w[(Q_a-Q_b)^-].\label{eq:fixbreak}
\end{equation}
These improvement and degradation masses reproduce the metric difference (Section~\ref{sec:item-level}). For complete pipelines with different executed stages, we use the utility of a pipeline $\pi$ with score $Q_\pi$ and total per-input cost $C_\pi$,
\begin{equation}
J_\lambda(\pi)=A(Q_\pi)-\lambda\,\mathbb E[C_\pi].\label{eq:pipeline-utility}
\end{equation}
Eq.~\eqref{eq:utility} is its incremental form for deferral from a common specialist: $U_\lambda(g)=J_\lambda(\pi_g)-J_\lambda(\pi_s)$, where $\pi_g$ is the gated pipeline, with score $H_g$, and $\pi_s$ the specialist alone. The identity holds when $c$ accounts for every cost the policy adds to the specialist, including any routing overhead on inputs that are not deferred (none for confidence gates, which read the specialist's own output; a gate that also reads a second encoder adds that encoder's cost, about \$0.01 per 1{,}000 images, on every input). For any two pipelines $a,b$, $J_\lambda(a)-J_\lambda(b)$ is the difference of Eq.~\eqref{eq:fixbreak} minus $\lambda(\mathbb E[C_a]-\mathbb E[C_b])$. This extends the same accounting to decomposition and reasoning without requiring binary scores or a selection gate. Building on learning-to-defer and cascade formulations \cite{mozannar2020consistent,jitkrittum2023when}, we thus adapt this accounting into a unified analytical framework for heterogeneous fusion, connecting model selection, information transfer, role decomposition and reasoning allocation under accuracy--cost constraints.

\subsection{Four decisions governed by the same utility}\label{sec:axes}

A policy can change more than the selection threshold (Figure~\ref{fig:overview}). We investigate four ways to change Eq.~\eqref{eq:utility}:
\begin{itemize}
\item \textbf{Selection} (Section~\ref{sec:selection}): choose $g(z)$ to identify positive utility. The standard gate defers the $b$ fraction of inputs with lowest confidence, e.g. $g=\mathbf{1}[\max_y p_s(y\mid x)\leq t_b]$. We also test learned gates and planners.
\item \textbf{Information transfer} (Section~\ref{sec:information}): change the prompt $\tau(x,o(x))$ and hence $V$, testing how ranking, probabilities and other evidence affect $\kappa$ and $\beta$.
\item \textbf{Role decomposition} (Section~\ref{sec:decomposition}): replace the whole-input VLM score $V$ by the score $V_\pi$ of a pipeline $\pi$ that assigns semantic interpretation, verification or localisation to different models, changing both its score and cost.
\item \textbf{Reasoning budget} (Section~\ref{sec:budget}): vary test-time thinking tokens and assess the resulting marginal gain and cost. Model size and call rate also affect expenditure.
\end{itemize}

\subsection{Tasks, specialists and VLMs}\label{sec:setup}

We cover six capability types, each with the strongest cheap specialist we could assemble
(Table~\ref{tab:setup}; Supplementary Figure~S2 shows one example of each).

\begin{table*}[tbp]
\centering
\small
\caption{Tasks, cheap specialists and evaluation pools. Individual VLM configurations cover all or part of these pools (Supplementary Table~S5). Paired comparisons always use shared items.}
\label{tab:setup}
\begin{adjustbox}{max width=\textwidth}
\begin{tabular}{@{}llll@{}}
\toprule
Capability & Benchmark (subset) & Cheap specialist(s) & Metric \\
\midrule
Fine-grained recognition & Stanford Cars~\cite{krause2013cars}, CUB-200-2011~\cite{wah2011cub}, FGVC Aircraft~\cite{maji2013aircraft}, & linear probes on DINOv2-B/14~\cite{oquab2024dinov2}, & accuracy \\
 & Oxford-IIIT Pet~\cite{parkhi2012pets} & DINOv3-B/16~\cite{simeoni2026dinov3}, SigLIP~2 So400m/16~\cite{tschannen2025siglip2}; & \\
 & (1{,}000-image stratified test subsets) & two-encoder ensemble & \\
Text-defined products & FineGrainOCR~\cite{finegrainocr}, 256 SKUs (1{,}000) & SigLIP~2 probe; OCR TF-IDF probe & accuracy \\
Geometry & CV-Bench 3D~\cite{tong2024cambrian} Depth / Distance (100 + 100); & Depth Pro~\cite{bochkovskii2025depthpro}; Depth Anything V2~\cite{yang2024dav2} & accuracy \\
 & NYU Depth v2~\cite{silberman2012nyu}, new depth-order questions & & \\
 & (200 point pairs + 200 object pairs) & & \\
Reasoning segmentation & ReasonSeg~\cite{lisa2024} val (200) and test (779) & Grounding DINO~\cite{liu2024groundingdino} + SAM 2.1~\cite{ravi2025sam2}; & gIoU, cIoU \\
 & & SigLIP~2 re-ranking of its boxes & \\
Described-object grounding & D$^3$~\cite{xie2023d3}, 955 queries on 240 images & Grounding DINO + SigLIP~2 scoring & balanced score \\
 & (+40 calibration images); GroundingME~\cite{groundingme} & & \\
 & (805 + 200 calibration descriptions) & & \\
Object existence & POPE-adversarial~\cite{li2023pope} (1{,}000 + 300 calibration) & SigLIP~2 image--text score; & accuracy \\
 & & Grounding DINO box score & \\
\bottomrule
\end{tabular}
\end{adjustbox}
\end{table*}

The VLMs span an open 8B model, an open 12B model and three closed models: Qwen3-VL-8B~\cite{qwen3vl2025} (Instruct and Thinking),
Gemma~4 12B~\cite{gemma4}, Gemini~2.5 Flash~\cite{gemini25_2025} with thinking budgets of 0, 1k, 4k and 16k tokens,
Gemini~2.5 Pro (128 and 4k tokens) and Gemini~3.1 Pro~\cite{gemini31card} (low and high thinking level). Supplementary Table~S5 shows which configuration was run on which
benchmark. The open models are the Hugging Face releases
\texttt{Qwen/Qwen3-VL-8B-Instruct}, \texttt{Qwen/Qwen3-VL-8B-Thinking} and \texttt{google/gemma-4-12B-it}, run
locally in bfloat16 with greedy decoding. The closed models are the Vertex AI endpoints \texttt{gemini-2.5-flash},
\texttt{gemini-2.5-pro} and \texttt{gemini-3.1-pro-preview}, queried between 5 October and 29 November 2026 at
temperature 0. Every answer, with its token counts, is cached and released. For
recognition, the VLM receives the specialist's top-3 candidates unless stated otherwise (Section~\ref{sec:information}
varies this hand-off). For the other tasks it receives the benchmark prompt. All prompts, and the implementation details needed to reproduce every number
(seeds, splits, thresholds, model identifiers, bootstrap and test settings), are in the supplementary material
(Sections~S6 and S7).

\paragraph{Experimental coverage and comparison conventions}\label{sec:coverage} The results map (Figure~\ref{fig:results-map}) is descriptive. Its cells select the highest-scoring available model, and nominal intervals do not account for that choice. Recognition VLMs on all inputs still receive the specialist's top-three candidates, so they are not independent VLMs. The hand-off cells marked $^\dagger$ use different recognition heads and are not ranked against other cells. ``n/a'' denotes a role split that is not applicable under the studied task design, and ``--'' an experiment not run. In particular, we did not train routers on the small ReasonSeg validation or CV-Bench subsets. Supplementary Section~S10.1 specifies each column, coverage and ranking convention. The inferential contrasts are those in Sections~\ref{sec:selection}--\ref{sec:budget}.

\subsection{Evaluation protocol}\label{sec:protocol}

Every reported comparison is derived from cached per-item outputs under four common principles.

\paragraph{Strong references} Compare the assisted pipeline against its specialist and the strongest tested inexpensive alternative, not only against the weaker constituent. Trivial presence baselines are also checked (always absent scores 50 on D$^3$ and GroundingME, and exceeds the detector on GroundingME).

\paragraph{Paired evaluation} Use the same items and 95\% paired bootstrap intervals (5,000 resamples). Resample by image whenever queries or heads share an image. Report nominal intervals unless stated, with pooled contrasts, replication and Holm correction for the richer-evidence family. Selected maxima in Figure~\ref{fig:results-map} are descriptive, not simultaneous statistical tests.

\paragraph{Held-out selection} Tune specialist thresholds on separate calibration items, and choose deferral budgets on validation outputs or by image-grouped out-of-fold selection. Learned selectors and fusion weights are cross-fitted, and no item is scored with a policy selected using its own label. Nested bootstrap redoes operating-point selection within resamples, and a fixed development/held-out split and fold-seed checks assess robustness. Plain intervals are reported by default, and changed interpretations under nested intervals are marked. Full details and sensitivity results are in Supplementary Sections~S4 and S7.

\paragraph{Measured cost} Report dollars per 1,000 inputs from logged API input, output and thinking tokens and measured local inference time (L4, \$0.85/h; batch size 1, 50 inputs after warm-up; Table~\ref{tab:compute}). The full pipeline cost includes the specialists and any extra model executed to construct gate features. FineGrainOCR's OCR reader is a paid API (about \$1.50 per 1,000 images). Figures and tables distinguishing VLM-only spend from total cost state this explicitly. See Section~\ref{sec:budget-frontier} and Supplementary Section~S7.1.

\begin{table}[tbp]
\centering
\small
\caption{Compute of the cheap specialists, and of the local VLM for comparison, on one NVIDIA L4: GPU-seconds per
input (mean over 50 inputs) and dollars per 1{,}000 inputs at \$0.85 per GPU-hour.}
\label{tab:compute}
\begin{adjustbox}{max width=\columnwidth}
\begin{tabular}{@{}lcc@{}}
\toprule
Pipeline & GPU-s / input & \$ / 1k \\
\midrule
Frozen encoder + probe (SigLIP~2 / DINOv3 / DINOv2) & 0.05 / 0.05 / 0.03 & 0.01 \\
Grounding DINO + SAM~2.1 & 1.13 & 0.27 \\
\quad + SigLIP~2 re-ranking & 1.54 & 0.36 \\
Grounding DINO + SigLIP~2 scoring (D$^3$) & 1.23 & 0.29 \\
\quad stage: Grounding DINO, top-5 boxes & 0.84 & 0.20 \\
\quad stage: SigLIP~2 re-ranking of 5 boxes & 0.42 & 0.10 \\
\quad stage: SAM~2.1 mask from one box & 0.34 & 0.08 \\
Depth Pro & 0.65 & 0.15 \\
Qwen3-VL-8B, one box answer & 2.50 & 0.59 \\
\bottomrule
\end{tabular}
\end{adjustbox}
\end{table}

\section{When to fuse: selection and deferral}\label{sec:selection}

Can confidence identify inputs with positive conditional gain? We first test the standard policy on fine-grained recognition: the specialist answers, and its least-confident
inputs are deferred to a VLM that chooses among the specialist's top three candidates. The results are measured
against the specialist alone and, crucially, against an equally cheap alternative fusion: a second frozen encoder.
Throughout the paper, the \emph{two-encoder ensemble} denotes feature-level fusion: a single linear probe trained on
the concatenated frozen representations of the two encoders, rather than an average of independent classifiers'
predictions. For the recognition experiments, this gives a strong feature-level fusion baseline against which to
evaluate decision-level deferral from the specialist to a VLM.

\subsection{Deferral against the right reference}\label{sec:sel-main}

\begin{figure*}[tbp]
\centering
\includegraphics[width=\textwidth]{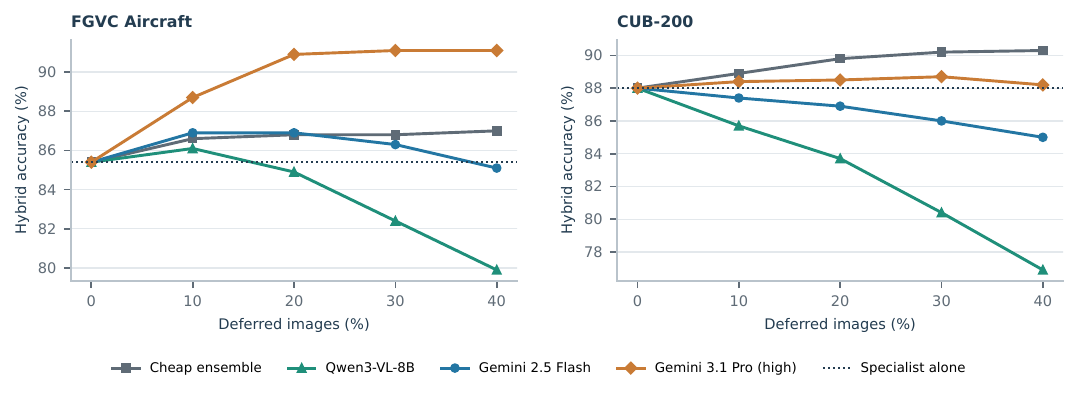}
\caption{Hybrid accuracy as the share of least-confident images deferred to each VLM grows (SigLIP~2 specialist), over the evaluated budgets (0--40\%). Operating points are optimal only within this range. The cheap two-encoder ensemble is shown for comparison.}
\label{fig:deferral}
\end{figure*}

Table~\ref{tab:selection} reports, for each dataset, the gain of each fusion over the specialist alone at a budget
chosen out of fold or on validation answers (Section~\ref{sec:protocol}). Figure~\ref{fig:deferral} shows the deferral
curves for the SigLIP~2 specialist over the evaluated budgets. Three patterns hold across datasets and VLMs.

\begin{table*}[tbp]
\centering
\small
\caption{Deferral gains over the specialist alone (points; 95\% paired bootstrap CI) at a budget chosen on
validation (Qwen) or by two-fold cross-fitting (others), on 1{,}000-image test subsets. The VLM chooses among the
specialist's top three candidates (FineGrainOCR: anonymised candidates with one reference image each). Cost: VLM
spend per 1{,}000 images at the selected budget (the specialists' own compute is in Table~\ref{tab:compute}). ``---'': not run.
The second-encoder rows use the ensemble only on the deferred least-confident images, at the cross-fitted budget;
applied to every image it gives 90.3 (CUB), 87.1 (Aircraft), 95.9 (Cars) and 96.5 (Pets), the values used in
Tables~\ref{tab:planner} and~\ref{tab:casebook}. Intervals: plain paired bootstrap; $^\ddagger$: significant under it
but not under the nested bootstrap (Section~\ref{sec:protocol}).}
\label{tab:selection}
\begin{adjustbox}{max width=\textwidth}
\begin{tabular}{@{}lcccccc@{}}
\toprule
 & \multicolumn{5}{c}{SigLIP~2 specialist} & DINOv2 specialist \\
\cmidrule(lr){2-6}\cmidrule(l){7-7}
Fusion & Aircraft & CUB & Cars & Pets & FineGrainOCR & Cars \\
\midrule
specialist alone (accuracy) & 85.4 & 88.0 & 96.6 & 96.1 & 83.2 & 88.3 \\
\midrule
+ second encoder (ensemble) & $+1.1$ [$-0.2$, $+2.5$] & $+2.1$ [$+1.0$, $+3.4$] & $0.0$ & $+0.2$ & $+1.9$ [$+0.5$, $+3.3$] & $+6.9$ [$+5.2$, $+8.7$] \\
+ OCR reader & --- & --- & --- & --- & $+4.4$ [$+3.0$, $+5.9$] & --- \\
\midrule
+ Qwen3-VL-8B & $0.0$ & $0.0$ & $0.0$ & $0.0$ & --- & $+2.2$ [$+0.6$, $+3.9$] \\
+ Gemma~4 12B & $-0.1$ & $0.0$ & $0.0$ & $-0.1^\ddagger$ & --- & --- \\
+ Gemini~2.5 Flash & $+1.2$ [$-0.1$, $+2.5$] & $-0.4^\ddagger$ & $0.0$ & --- & $-0.5^\ddagger$ & --- \\
+ Gemini~3.1 Pro (high) & $+5.3$ [$+3.5$, $+7.2$] & $0.0$ & --- & --- & $+2.8$ [$+1.5$, $+4.1$] & --- \\
\quad cost / 1k images & \$6.45 & \$5.84 & & & \$7.94 & \\
\bottomrule
\end{tabular}
\end{adjustbox}
\end{table*}

\paragraph{The selected budget is usually zero} With the SigLIP~2 specialist, the budget chosen on held-out data is
0\% for the open VLMs and for Gemini~2.5 Flash on CUB, Cars and FineGrainOCR (the modal choice among the tested
budgets of 10--40\%), and the out-of-fold gains are between $-0.5$ and $0.0$ points: at the tested budgets, deferring
to these VLMs does not improve on the stronger specialist. With the weaker DINOv2 specialist on Cars, Qwen3-VL-8B
gains $+2.2$ points. The VLM is less accurate than the
specialist in nearly every confidence decile (Figure~\ref{fig:uncertainty}a, b). On FGVC Aircraft, sorted into deciles of the specialist's
confidence, Gemini~2.5 Flash is more accurate than SigLIP~2 only in the least-confident decile (54\% vs 39\%) and ties
in the second. From the third decile on, the specialist is 1--23 points ahead, and Qwen3-VL-8B trails it in every
decile but the first. On CUB, Flash trails the specialist in every decile. Gemini~3.1 Pro, by contrast, leads the
specialist in the three least-confident Aircraft deciles (72\% vs 39\%, 89\% vs 67\%, 87\% vs 85\%) and ties in the
fourth, while on CUB its lead is at most 4 points and it trails in the fourth decile.

\paragraph{A second cheap encoder matches or beats the VLM} Where deferral helps, an equally cheap fusion helps as
much or more. With a DINOv2 specialist on Stanford Cars, deferring to Qwen3-VL-8B gains $+2.2$ points; deferring instead to the probe on the
concatenated DINOv2 and SigLIP~2 features gains $+6.9$. On FineGrainOCR, whose classes differ mainly by printed text, an OCR reader
fused with the encoder at the decision level (the average of the two probes' class probabilities) gains $+4.4$ points for about \$1.50 per 1{,}000 images of OCR API spend, more than Gemini~3.1 Pro ($+2.8$, at about \$8 per 1{,}000
images).

\paragraph{The strongest reasoner wins where it brings a capability} The single clear VLM win is Gemini~3.1 Pro on
FGVC Aircraft. At the cross-fitted budget (most often 20\%) it gains $+5.3$ [$+3.5$, $+7.2$] points over the
specialist. On the deferred images it corrects far more than it breaks: at a 20\% budget, Gemini~3.1 Pro is right on 80\% of
them and the specialist on 53\%. Deferring 20--40\% of the images to Pro beats even the two-encoder ensemble applied
to every image (87.1\%), by $+3.8$ [$+2.0$, $+5.5$] to $+4.0$ [$+1.9$, $+6.1$] points; at 10\% the margin is
$+1.6$ [$-0.1$, $+3.3$]. This is the only case in which a VLM clearly beats the cheap fusion. The two are different operating points rather
than a winner and a loser: Pro deferral costs about \$6.45 per 1{,}000 images at the cross-fitted budget, about 300
times the ensemble's \$0.02 and 80 times the VLM spend of the best Gemini~2.5 Flash deferral, but it removes about a
quarter of the ensemble's remaining error (36 more correct images per 1{,}000). Where errors are costly, for example
when the alternative is manual verification, that price can be justified (Section~\ref{sec:budget-frontier}). On CUB, the same model adds
nothing at any budget up to 40\% ($+0.4$ to $+0.7$ points over the specialist, not significant), and it stays
1.6--1.9 points below the ensemble.

\subsection{Is a better routing signal the answer?}\label{sec:sel-learned}

These results could reflect a poor gate rather than a poor partner: the top-1 probability may simply send the wrong
images. We therefore replace it with learned gates trained, by five-fold cross-fitting, on exactly the information
available at deployment---the specialist's sorted probabilities, its entropy and margin, and the cheap second
opinion (agreement with the two-encoder ensemble and the ensemble's confidence)---to predict, per image, the
\emph{benefit} of deferring (VLM right minus specialist right). Because these features need the second encoder's
output, a learned gate runs both encoders on every image before deciding: its cost is that of the two-encoder fusion
(about \$0.02 per 1{,}000 images, Table~\ref{tab:compute}) plus its VLM calls. The comparisons below are at equal VLM
call rates, where this difference is negligible next to the VLM spend, but it means a learned gate is never cheaper
than the cheap fusion it must beat.

At the same call rate, the learned gate is much better than the confidence gate wherever the VLM often overturns
correct answers: with Qwen3-VL-8B on Stanford Cars it keeps 93.8\% accuracy at a 40\% call rate where the confidence
gate falls to 89.2\%. It has learned where \emph{not} to
defer. Over five cross-fitting fold seeds, the learned-minus-confidence differences vary by a median of 0.7 points
(at most 2.3): effect directions are stable for statistically significant results, although significance itself is
sensitive to the fold assignment in a substantial fraction of comparisons (80 of 228; Supplementary Table~S2). Allowed to decide how many images to defer (route only predicted benefit $> 0$), it improves over the
specialist alone in exactly the cases where Table~\ref{tab:selection} already shows a capability gap---Gemini~3.1 Pro
on Aircraft ($+6.0$ [$+4.2$, $+7.9$]) and Qwen with the weaker DINOv2 specialist on Cars ($+3.4$ [$+1.6$, $+5.2$])---and
otherwise stays between $-2.9$ and $+1.2$ points of it. A multi-expert router that chooses per image among the
specialist, the ensemble and the VLM, with a price on each VLM call, sends 0--13\% of the images to the VLM and gains
at most $+1.1$ points over the fixed policy ``ensemble, plus confidence-based deferral at the same rate''. The same abstaining router, trained on the specialists' scores and their agreement (both models' top scores, the
number of boxes above each threshold, and the distance of the deciding score from its threshold), behaves alike
on the presence tasks: it gains over the specialist where confidence deferral already gains (POPE $+8.5$ [$+6.1$,
$+11.0$], D$^3$ $+12.3$ [$+8.3$, $+16.4$], Qwen3-VL-8B) but never beats the confidence gate at its own call rate
($-0.8$ to $-3.4$ points). On GroundingME, where the VLM lacks the capability, it defers 29--34\% of the queries
and still loses to the specialist ($-3.4$ to $-4.0$), although it loses far less than the confidence gate at the
same rate ($+7.2$ to $+11.1$ points better): again, what it learns is where \emph{not} to defer.

Classic dynamic ensemble selection (OLA, KNORA-E/U \cite{woods1997combination,ko2008dynamic}) and score-level fusion provide two further controls. Neither reliably beats the two-encoder fusion across recognition datasets. Adding Qwen likelihoods to the ensemble gives a narrow gain on Aircraft ($+1.2$ [$+0.3$, $+2.2$] points), not on the other datasets. Supplementary Section~S10.3 reports their settings and complete contrasts.

Meanwhile the oracle that defers exactly the images Gemini~2.5 Flash gets right and the specialist wrong would
reach 91.6\% on CUB (specialist: 88.0\%) and 92.1\% on Aircraft (85.4\%). This oracle defers only 3.6\% and 6.7\% of
the images, so its gain is available at every budget we test (10--40\%), whereas confidence deferral at those budgets
gains nothing or loses (Table~\ref{tab:decomp}). That headroom exists, but none of the tested scalar or learned signals recovers it.

\subsection{Can a planner see the VLM's competence?}\label{sec:sel-planner}

Could a VLM seeing the input exploit competence that specialist scores cannot reveal? We ask Gemini~2.5 Flash to select one pipeline given the image, request, expert descriptions and costs, with or without held-out accuracy priors. A deterministic prior-only selector uses the same accuracy information without the image. All selected pipelines are evaluated from cached outputs. Only the planner's choices require extra calls (Supplementary Section~S10.4).

\begin{table*}[tbp]
\centering
\small
\caption{An LLM planner (Gemini~2.5 Flash) choosing one pipeline per input, against the best fixed pipeline and the
per-input oracle: zero-shot, and told each pipeline's measured score on the other half of the task's inputs
(``+ priors''), and a deterministic prior-only selector that, without seeing the input, picks the pipeline with the highest
of those out-of-fold priors (equivalently, the best fixed pipeline chosen on the other half). The best fixed pipeline and the oracle are taken over the candidate pipelines offered to the planner on each task (Supplementary Section~S10.4), not over every pipeline evaluated elsewhere in the paper. Difference to the best fixed pipeline with 95\% paired bootstrap CI (clustered by image for D$^3$).
``VLM'': share of inputs sent to a pipeline that calls a VLM.}
\label{tab:planner}
\begin{adjustbox}{max width=\textwidth}
\begin{tabular}{@{}lccccccccc@{}}
\toprule
 & & & \multicolumn{3}{c}{Planner, zero-shot} & \multicolumn{3}{c}{Planner + priors} & \multicolumn{1}{c}{Prior-only} \\
\cmidrule(lr){4-6}\cmidrule(lr){7-9}\cmidrule(lr){10-10}
Task (metric) & Best fixed pipeline & Oracle & Score & $-$ best fixed & VLM & Score & $-$ best fixed & VLM & $-$ best fixed \\
\midrule
FGVC Aircraft (acc.) & ensemble, 87.1 & 93.9 & 71.2 & $-15.9$ [$-19.0$, $-12.8$] & 60\% & 85.3 & $-1.8$ [$-3.2$, $-0.4$] & 3\% & $-1.7$ [$-2.8$, $-0.7$] \\
CUB-200 (acc.) & ensemble, 90.3 & 92.8 & 71.8 & $-18.5$ [$-21.1$, $-15.9$] & 52\% & 89.8 & $-0.5$ [$-1.0$, $-0.1$] & 0\% & $0.0$ \\
ReasonSeg val (gIoU) & VLM box, 60.1 & 71.3 & 56.1 & $-4.0$ [$-6.9$, $-1.2$] & 86\% & 58.6 & $-1.4$ [$-3.1$, $-0.2$] & 96\% & $0.0$ \\
D$^3$ (balanced) & VLM, 1k thinking, 75.3 & 88.2 & 57.1 & $-18.2$ [$-22.7$, $-13.7$] & 26\% & 75.0 & $-0.3$ [$-1.1$, $+0.4$] & 79\% & $0.0$ \\
\bottomrule
\end{tabular}
\end{adjustbox}
\end{table*}

The zero-shot planner is 4--19 points below the best fixed pipeline (Table~\ref{tab:planner}). Accuracy priors close most of the gap (0.3--1.8 points below), but the planner never exceeds the deterministic prior-only selector. The per-input oracle remains 2.5--12.9 points above the best fixed pipeline. Thus the tested planner shows no incremental benefit from seeing the input beyond using the experts' global competence. This conclusion holds under alternative treatments of unreadable choices (Supplementary Table~S8), but it does not establish a limit for agentic systems in general.

\subsection{Why uncertainty is an incomplete signal}\label{sec:sel-why}

\begin{figure*}[tbp]
\centering
\includegraphics[width=\textwidth]{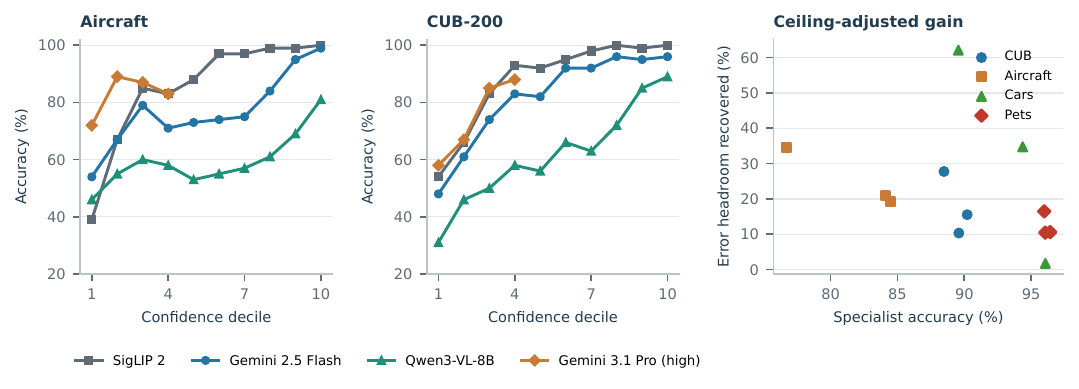}
\caption{(a, b) Accuracy of the specialist and of three VLMs within deciles of the specialist's confidence (Gemini~3.1 Pro: the four least-confident deciles, where it was run). (c) Ceiling-adjusted gain of fusing a second cheap encoder: the gain divided by the specialist's remaining error (100 minus its accuracy), i.e.\ the net fraction of the remaining error recovered ($\Delta A / P(S = 0)$, Section~\ref{sec:decomp}), for 4 datasets $\times$ 3 encoders on the full test sets (not the 1{,}000-image subsets of Table~\ref{tab:selection}). The normalisation removes the arithmetic ceiling on the absolute gain, not every difference in task difficulty; the rank correlations are descriptive (12 pairs, not independent).}
\label{fig:uncertainty}
\end{figure*}

Uncertainty measures where the specialist is likely to be wrong. Deferral pays only if the VLM is likely to be right
on \emph{those} inputs, which depends on whether it brings a capability the specialist lacks. Three observations
separate the two.

First, the VLM's errors are largely unrelated to the specialist's: answering without candidates, it is right on only
19--27\% of the images SigLIP~2 gets wrong on CUB and Aircraft, and the correlation between their errors is weak
($\phi = 0.06$--$0.19$). Low specialist confidence therefore selects inputs that are hard for the specialist, not inputs
that are easy for the VLM. Nor is the VLM a substitute for the specialist: choosing among the specialist's top-3
candidates on every Aircraft, CUB and Cars image, Qwen3-VL-8B is 2.6 (Cars, DINOv2) to 27.5 (CUB, DINOv2) points
below the specialist alone, Gemma~4 12B 18--34 points below it (Figure~\ref{fig:results-map}), and Gemini~2.5 Flash
6.1 (CUB) and 8.3 (Aircraft) points below it.

Table~\ref{tab:decomp} measures the terms of Eq.~\eqref{eq:dk} on the images a 40\% budget defers. The VLM is not
incompetent on these: with candidates, it is right on 24--72\% of the specialist's errors there. For every VLM but
Gemini~3.1 Pro, deferral loses anyway, because even among its least-confident images the specialist is right on
68--92\% of them, and the VLM breaks 8--53\% of those correct answers. The broken mass exceeds the fixed mass in every
such row: by $0.3$ points for Gemini~2.5 Flash on Aircraft (not significant) and by 2.3--12.8 points elsewhere.
Gemini~3.1 Pro on Aircraft shows the opposite regime. It fixes 72\% of the specialist's errors and breaks 12\% of its
correct answers, so the fixed mass (9.1 points) exceeds the broken mass (3.4), a net gain of $+5.7$ [$+3.6$, $+8.0$].
On CUB the same model fixes 44\% and breaks 15\%, and the two masses balance ($+0.2$ [$-1.7$, $+2.0$]).
The breakage rate $\hat\beta$ separates the models. It is 0.08--0.23 for Gemini~2.5 Flash, 0.12--0.15 for Gemini~3.1
Pro and 0.23--0.53 for the open 8--12B VLMs, which is why the weaker VLMs lose most. It is also the term that the ranking and confidence hand-off of
Section~\ref{sec:info-rank} reduces. Confidence estimates $d$ rather than the full conditional utility, which also depends on $\kappa$ and $\beta$.

\begin{table*}[tbp]
\centering\small
\caption{The gain decomposition of Eq.~\eqref{eq:dk} measured on the 40\% least-confident images of each 1{,}000-image test subset (SigLIP~2 linear probe; names-only top-3 prompt). $\hat d$: share of these images the specialist gets wrong; $\hat\kappa$: VLM accuracy on them; $\hat\beta$: VLM error rate on the deferred images the specialist gets right. Fixed and broken: shares of all 1{,}000 images (Eq.~\eqref{eq:gain}) within the deferred 40\%; net: their difference, with a 95\% bootstrap CI. Oracle gain over the available coverage: deferring exactly the images the VLM fixes, among the images it answered ---all 1{,}000 for Gemma, Qwen and, on Aircraft and CUB, Gemini 2.5 Flash (so the oracle can exceed Fixed, which counts only the deferred 40\%), the deferred 40\% for Flash on Cars and for Gemini 3.1 Pro (where the two coincide). It needs a budget equal to its own size, at most 9.1\% of the images.}
\label{tab:decomp}
\begin{adjustbox}{max width=\textwidth}
\begin{tabular}{@{}llrrrrrlr@{}}
\toprule
Dataset & VLM & $\hat d$ & $\hat\kappa$ & $\hat\beta$ & Fixed & Broken & Net [95\% CI] & Oracle (coverage) \\
\midrule
Aircraft & Gemini 2.5 Flash & 0.32 & 0.48 & 0.23 & 6.1 & 6.4 & $-0.3$ [$-2.5$, $+1.9$] & 6.7 \\
 & Gemini 3.1 Pro (high) & 0.32 & 0.72 & 0.12 & 9.1 & 3.4 & $+5.7$ [$+3.6$, $+8.0$] & 9.1 \\
 & Gemma 4 12B & 0.32 & 0.39 & 0.51 & 4.9 & 14.1 & $-9.2$ [$-11.9$, $-6.6$] & 5.5 \\
 & Qwen3-VL-8B & 0.32 & 0.46 & 0.41 & 5.8 & 11.3 & $-5.5$ [$-8.1$, $-3.0$] & 6.2 \\
\addlinespace
CUB & Gemini 2.5 Flash & 0.26 & 0.35 & 0.22 & 3.6 & 6.6 & $-3.0$ [$-5.0$, $-1.0$] & 3.6 \\
 & Gemini 3.1 Pro (high) & 0.26 & 0.44 & 0.15 & 4.6 & 4.4 & $+0.2$ [$-1.7$, $+2.0$] & 4.6 \\
 & Gemma 4 12B & 0.26 & 0.27 & 0.53 & 2.8 & 15.6 & $-12.8$ [$-15.3$, $-10.3$] & 3.2 \\
 & Qwen3-VL-8B & 0.26 & 0.26 & 0.47 & 2.7 & 13.8 & $-11.1$ [$-13.6$, $-8.7$] & 2.7 \\
\addlinespace
Cars & Gemini 2.5 Flash & 0.08 & 0.24 & 0.08 & 0.8 & 3.1 & $-2.3$ [$-3.6$, $-1.1$] & 0.8 \\
 & Gemma 4 12B & 0.08 & 0.27 & 0.28 & 0.9 & 10.2 & $-9.3$ [$-11.4$, $-7.4$] & 0.9 \\
 & Qwen3-VL-8B & 0.08 & 0.27 & 0.23 & 0.9 & 8.3 & $-7.4$ [$-9.2$, $-5.6$] & 0.9 \\
\addlinespace
Pets & Gemma 4 12B & 0.10 & 0.58 & 0.24 & 2.2 & 8.6 & $-6.4$ [$-8.5$, $-4.3$] & 2.2 \\
 & Qwen3-VL-8B & 0.10 & 0.53 & 0.23 & 2.0 & 8.3 & $-6.3$ [$-8.3$, $-4.4$] & 2.0 \\
\bottomrule
\end{tabular}
\end{adjustbox}
\end{table*}

Second, what the VLM adds shrinks with the specialist's strength. Across four datasets and three encoders, the gain of
the cheap second-encoder fusion falls with the specialist's accuracy (Spearman $\rho = -0.89$ over 12
dataset--encoder pairs), from $+8.1$ points for DINOv2 on Aircraft (76.7\%) to below $+1$ point on saturated
pairs (around 96\%). Part of this is a ceiling---the possible gain is at most the specialist's remaining error---but
not all of it: as a share of that remaining error, the net recovered fraction still tends to fall with accuracy (descriptively, $\rho = -0.56$;
Figure~\ref{fig:uncertainty}c), from 35--62\% for the weakest specialists on Aircraft and Cars to 2--17\% on the
saturated pairs. VLM deferral follows the same pattern: Qwen3-VL-8B's oracle gain on Cars (deferring exactly the images it gets right
and the specialist wrong) collapses from $+6.6$ [$+5.1$, $+8.2$] points over DINOv2 (88.3\%) to $+0.9$ [$+0.4$,
$+1.6$] over SigLIP~2 (96.6\%).

Third, on CUB and Aircraft, where SigLIP~2 and DINOv3 remain at 84--90\%, the alternative read-outs of the same
embedding that we tested (an MLP head, $k$-NN re-ranking) do not recover these errors, while adding information---a
second encoder or a model with different knowledge---does. The tested prompt variants do not reliably recover these errors (Section~\ref{sec:information}). Selection therefore requires a signal of net benefit, not just of specialist difficulty, and the strongest inexpensive alternative remains an essential reference.

\section{What to fuse: information transfer}\label{sec:information}

Selection chooses where to fuse. Information transfer changes what the VLM does on those inputs. We ask whether transferring specialist information improves correction, reduces breakage, or both. Recognition provides the detailed controlled study. Six further tasks test whether the same mechanism appears outside recognition.

\subsection{Setup}\label{sec:info-setup}

We vary the specialist head and its training objective to test whether the effects of information transfer depend on
a particular classifier or confidence distribution. The heads are a robustness control, not competing recognition
methods. We train five heads with different losses on frozen SigLIP~2 features (cross-entropy, label smoothing, focal,
ArcFace, CosFace; one hidden layer, temperature-scaled on validation) for FGVC Aircraft and CUB-200. For each head
and dataset, the 40\% least-confident images of the 1{,}000-image test subset are deferred to the VLM (400 images);
the deferred set depends only on the head. On these images the VLM receives one hand-off variant at a time:
We compare alphabetical names, ranked names and ranked names with calibrated or raw probabilities. Additional evidence variants test candidate-set size, reference images, hints, per-candidate checks, decisive regions and attributes. Qwen3-VL-8B and Gemini~2.5 Flash cover all five heads for the main contrasts; Gemini~3.1 Pro (low thinking) covers CE and ArcFace. Full prompts and coverage are in Supplementary Sections~S6 and S10.5.

\subsection{Ranking and confidence carry the gain, in proportions set by the VLM}\label{sec:info-rank}

Table~\ref{tab:handoff-pooled} decomposes the gain of the full hand-off over the names-only hand-off, pooled over
the five heads and both datasets (4{,}000 deferred answers per VLM on 1{,}092 distinct images; 1{,}600 on 977 images
for Gemini~3.1 Pro).

\begin{table*}[tbp]
\centering
\small
\caption{What carries the hand-off gain. VLM accuracy on the deferred images, pooled over 5 heads $\times$ 2
datasets (Gemini~3.1 Pro: 2 heads); differences in points with 95\% bootstrap CIs clustered by image. The last row
is the share of the VLM's answers that equal the specialist's top-1 when it receives the ranked probabilities;
the lower part gives the terms of Eq.~\eqref{eq:dk} on the deferred images.}
\label{tab:handoff-pooled}
\begin{adjustbox}{max width=\textwidth}
\begin{tabular}{@{}lccc@{}}
\toprule
Contrast & Qwen3-VL-8B & Gemini~2.5 Flash & Gemini~3.1 Pro (low) \\
\midrule
rank $-$ names & $+7.4$ [$+5.2$, $+9.5$] & $+4.5$ [$+2.5$, $+6.5$] & $+2.4$ [$+0.8$, $+4.0$] \\
rank + probabilities $-$ rank & $+13.9$ [$+11.2$, $+16.6$] & $+1.8$ [$+0.5$, $+3.2$] & $-1.0$ [$-2.4$, $+0.4$] \\
rank + probabilities $-$ names & $+21.2$ [$+17.9$, $+24.4$] & $+6.3$ [$+3.9$, $+8.7$] & $+1.4$ [$-0.6$, $+3.3$] \\
calibrated $-$ raw probabilities & $+0.9$ [$+0.3$, $+1.7$] & $+0.8$ [$+0.2$, $+1.5$] & --- \\
\midrule
answers equal to specialist top-1 & 94\% & 90\% & 83\% \\
\midrule
\multicolumn{4}{@{}l}{\emph{Two shared heads (CE, ArcFace); 474 specialist errors and 1{,}126 correct answers among the deferred}} \\
$\kappa$: VLM right on specialist errors (names / rank / + prob.) & 0.37 / 0.31 / 0.11 & 0.40 / 0.24 / 0.18 & 0.53 / 0.47 / 0.40 \\
$\beta$: VLM breaks a correct answer (names / rank / + prob.) & 0.44 / 0.30 / 0.01 & 0.21 / 0.08 / 0.03 & 0.10 / 0.05 / 0.03 \\
\bottomrule
\end{tabular}
\end{adjustbox}
\end{table*}

The three VLMs use the same hand-off in different proportions. For Gemini~2.5 Flash, presenting the same three
names in the specialist's order accounts for about 70\% of the total gain and the probabilities contribute the
rest. For the weaker Qwen3-VL-8B the order is reversed: the ranking adds $+7.4$ points, but the probabilities add
another $+13.9$---two thirds of a total gain of $+21.2$. With names alone, Qwen is right on only 42--59\% of the deferred
images, well below the specialist (64--72\%). With the ranked probabilities it chooses the specialist's top-1 in 94\%
of cases and ends 0.2--4.5 points above the specialist on these images. For Gemini~3.1 Pro, which is 9--16 points
more accurate than Flash on the same images with names alone, the ranking still helps ($+2.4$) but the probabilities
no longer add anything, and Pro departs from the specialist's top-1 most often (17\% of answers), gaining 6.8--12.5
points over the specialist on the deferred images.

\begin{figure*}[tbp]
\centering
\includegraphics[width=0.92\textwidth]{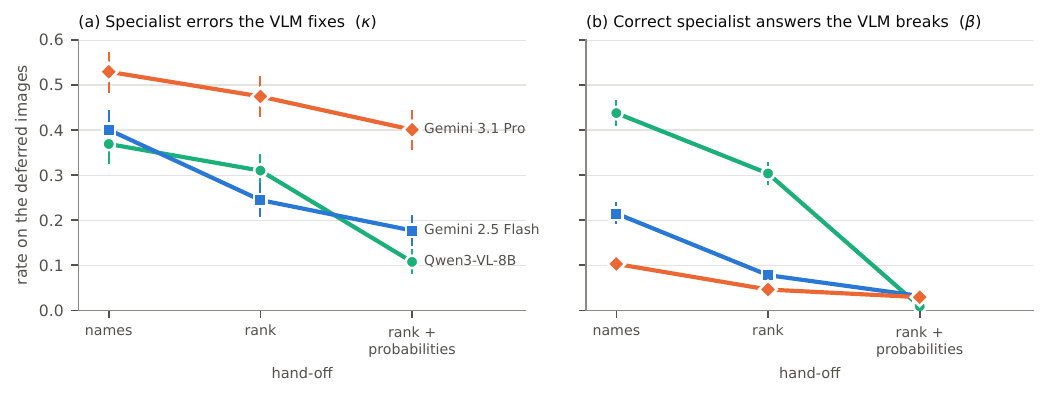}
\caption{How the hand-off works, in the terms of Eq.~\eqref{eq:dk}: on the 40\% least-confident images (two shared
heads, Aircraft and CUB; 474 specialist errors and 1{,}126 correct specialist answers per VLM), (a) the share of the
specialist's errors the VLM fixes and (b) the share of its correct answers the VLM breaks, as the hand-off grows from
the candidate names to the ranking and the probabilities. Bars: 95\% bootstrap CIs. For every VLM both rates fall; the correction rate falls more than the breakage rate for Flash and Pro. Weighted by the 474 errors and 1{,}126 correct answers, the breakage mass avoided exceeds the correction mass lost for every VLM. A VLM that always copied the specialist would sit at
$\kappa = \beta = 0$, so lower breakage alone does not justify the VLM: what matters is how much competence it keeps
(Section~\ref{sec:info-budget}).}
\label{fig:kappa-beta}
\end{figure*}

The decomposition of Eq.~\eqref{eq:dk} shows how the hand-off works (Figure~\ref{fig:kappa-beta};
Table~\ref{tab:handoff-pooled}, lower
part, on the cross-entropy and ArcFace heads that all three VLMs share). For every VLM, the ranking and the
probabilities \emph{lower} its competence $\kappa$ on the specialist's errors, because the VLM now follows the
specialist more often, and they also lower its breakage rate $\beta$ on the specialist's correct answers. The
conditional rates alone do not say which effect dominates: $\beta$ falls more than $\kappa$ for Qwen3-VL-8B
(0.44 to 0.01, against 0.37 to 0.11), but less for Gemini~2.5 Flash (0.21 to 0.03, against 0.40 to 0.18) and
Gemini~3.1 Pro (0.10 to 0.03, against 0.53 to 0.40). The gain depends on the weighted terms of Eq.~\eqref{eq:dk}: the
specialist is right on 1{,}126 of the 1{,}600 deferred answers and wrong on 474, so a change in $\beta$ weighs more
than twice as much as the same change in $\kappa$. In these masses, the breakage avoided exceeds the corrections
lost for every VLM---30.2 against 7.8 points for Qwen, 12.9 against 6.6 for Flash and 5.2 against 3.8 for Pro---and
the difference equals the shared-head gains reported below. The hand-off gains by \emph{stopping the VLM from
overturning correct specialist answers}, not by helping it fix the specialist's errors. A weak VLM breaks many
answers with names alone (Qwen3-VL-8B: $\beta = 0.44$), so it gains most, and with the probabilities it almost never
breaks one ($\beta = 0.01$), at the price of fixing only 11\% of the errors. A strong VLM breaks few answers to begin
with (Gemini~3.1 Pro: $\beta = 0.10$). The ranking still halves that rate, and Pro keeps most of its own competence
($\kappa = 0.47$ with the ranking, 0.40 with the probabilities). Across these three models, the marginal benefit of confidence decreases as names-only accuracy rises. With three
models this is an observation, not an established relationship. Restricted to
the two shared heads (1{,}600 answers on 977 images for each VLM), the comparison is like for like and the ordering
is unchanged: the probabilities add $+14.8$ [$+11.8$, $+17.9$] points for Qwen, $+1.2$ [$-0.2$, $+2.7$] for Flash and
$-1.0$ [$-2.4$, $+0.4$] for Pro, and the ranking adds $+7.7$, $+5.0$ and $+2.4$. The pooled result is not driven by
one head: the full hand-off beats names alone for every one of the ten head--dataset combinations with Qwen (all
intervals exclude zero) and with Flash (eight of ten intervals exclude zero).

\paragraph{Controls} The $2\times2$ order/framing experiment (Supplementary Table~S1) separates list order from expert framing. Qwen benefits from order without framing, whereas Flash benefits most when told the order is a ranking. The framing-effect contrast between models is $+4.0$ [$+0.6$, $+7.6$] points. Calibration adds only 0.8--0.9 points pooled over five heads and is not significant on the shared heads. Supplementary Section~S10.6 gives the full contrasts.

\subsection{A contrastive check beyond recognition}\label{sec:info-tasks}

We study information transfer in detail on recognition, where the specialist naturally supplies ranked candidates.
As a contrastive check, we ran the same hand-off on the six other tasks with one VLM, under a protocol fixed before
the runs (Gemini~2.5 Flash without thinking; every result reported; Supplementary Table~S6). The VLM is told the
specialist's answer (B) or its answer and confidence (C) before the unchanged benchmark prompt, and is compared with
the same VLM without the hand-off (A). The confidence is given only in the units it has: a presence probability
calibrated on the calibration split (POPE, D$^3$, GroundingME), the relative difference of the two depth estimates
(CV-Bench) or the detector score (ReasonSeg).

Across these tasks, the dominant pattern is the one seen on recognition: fewer harmful overrides of correct
specialist answers, generally with unchanged or fewer corrections of its errors. Whether that pays depends on the
change in both masses.

\paragraph{Geometry (CV-Bench)} The specialist is stronger here, and its answer alone lifts Flash by $+10.0$ [$+3.0$,
$+17.0$] points on depth order and $+8.0$ [$+1.0$, $+15.0$] on distance. The share of correct specialist answers that
Flash overrides falls from 15\% to 4\% and from 13\% to 4\%, yet the VLM still does not overtake Depth Pro (95 vs 99,
89 vs 91). The one small exception to the pattern is also here: on distance, the answer with its confidence fixes
specialist errors on 3\% of the questions, against 2\% without the hand-off.

\paragraph{Described objects (D$^3$)} Flash without the hand-off breaks almost as much as it fixes (23.0 against 26.9
points of the balanced score). The answer with its calibrated presence probability nearly halves the breakage (12.4)
while keeping most of the fixes (25.3), for $+9.0$ [$+6.2$, $+11.8$] points over Flash alone and $+12.9$ over the
specialist. The assisted VLM is better than both models alone, so the benefit cannot be explained by the VLM copying a
stronger specialist.

\paragraph{Object existence (POPE)} Flash rarely overrides a correct specialist answer (8\%), so the same shift costs
fixes, with no statistically significant net effect ($-1.0$ [$-2.8$, $+0.7$]).

\paragraph{Reasoning segmentation (ReasonSeg)} The detector's box alone cuts breakage (6.4 $\rightarrow$ 1.4 gIoU
points) but also fixes (32.7 $\rightarrow$ 25.3): the VLM anchors on the specialist's box, often a wrong one ($-2.3$
[$-7.1$, $+2.3$]). With the detector's score it fixes more again (29.9) and breaks less still (0.9), $+2.8$ [$-1.5$,
$+7.1$].

\paragraph{GroundingME} The specialist is below the trivial ``absent'' answer. Flash shows little agreement with it,
both on whether a matching object is present (3--6\% of the queries) and under our joint presence-and-localisation
criterion (2--5\%), and the score does not change detectably ($+0.9$ [$-0.8$, $+2.7$]).

\paragraph{What the confidence adds} Once the answer is known, the confidence's contribution (C $-$ B, Supplementary Table~S6) differs by task: $+5.8$
[$+3.6$, $+8.0$] on D$^3$ and $+5.1$ [$+1.7$, $+8.7$] on ReasonSeg, where it is a calibrated probability or a
detector score, but $-5.0$ [$-11$, $+1$] and $-3.0$ [$-9$, $+3$] on CV-Bench, where it is a raw depth margin and
seems to invite overrides (no detectable effect on POPE and GroundingME). The type of confidence is confounded here
with the task, the specialist and the prompt, so we read this as a hypothesis for future work, not as evidence that
calibrated probabilities are intrinsically more useful. The hand-off's net effect is the change in both terms,
$(F_C - F_A) + (B_A - B_C)$ for fixed mass $F$ and broken mass $B$: the hand-off improves accuracy when the reduction in
harmful overrides outweighs the loss of corrections, and in our experiments it did not overcome capability
limitations shared by the two models. Because A was run earlier than B and C (Supplementary
Section~S8), the contrasts with A could include a drift of the closed model. C $-$ B, run in the same session, is
the cleanest of them. Its cost is that of calling the VLM on every input
(Section~\ref{sec:budget-frontier}).

\subsection{Richer evidence does not help}\label{sec:info-evidence}

The ten richer-evidence variants do not reliably improve the corresponding hand-off after Holm correction (smallest adjusted $p=0.21$; Table~\ref{tab:handoff-variants}). The specialist's confidence is already a strong detector of its own errors, and its top three candidates include the true class on 91--97\% of deferred images. The main difficulty lies in choosing among them. Supplementary Section~S10.7 reports the individual contrasts and embedding-space controls.

\begin{table*}[tbp]
\centering
\small
\caption{Hand-off variants for the ArcFace head and Gemini~2.5 Flash: VLM accuracy on the 400 deferred images and
its difference to the names-only hand-off (95\% paired bootstrap CI). The specialist's own accuracy on these images
is 71.2\% (Aircraft) and 72.0\% (CUB).}
\label{tab:handoff-variants}
\begin{adjustbox}{max width=\textwidth}
\begin{tabular}{@{}lcc@{}}
\toprule
Hand-off & FGVC Aircraft & CUB-200 \\
\midrule
names (top-3, alphabetical) & 70.5 & 68.2 \\
2 candidates & 70.2 \; ($-0.2$ [$-3.2$, $+3.0$]) & 71.8 \; ($+3.5$ [$+0.0$, $+7.2$]) \\
5 candidates & 69.0 \; ($-1.5$ [$-4.8$, $+1.8$]) & 66.5 \; ($-1.8$ [$-4.8$, $+1.0$]) \\
reference images & 66.5 \; ($-4.0$ [$-8.5$, $+0.2$]) & 69.0 \; ($+0.8$ [$-3.5$, $+5.2$]) \\
distinguishing hints & 67.0 \; ($-3.5$ [$-6.5$, $-0.5$]) & 72.8 \; ($+4.5$ [$+1.5$, $+7.8$]) \\
yes/no checks & 68.5 \; ($-2.0$ [$-6.0$, $+2.0$]) & 75.2 \; ($+7.0$ [$+3.5$, $+10.8$]) \\
rank & 74.8 \; ($+4.2$ [$+0.8$, $+8.0$]) & 73.5 \; ($+5.2$ [$+1.2$, $+9.0$]) \\
rank + probabilities & 75.8 \; ($+5.2$ [$+1.2$, $+9.5$]) & 73.8 \; ($+5.5$ [$+1.0$, $+10.0$]) \\
\quad + hints & 75.8 \; ($+5.2$ [$+1.2$, $+9.5$]) & 74.8 \; ($+6.5$ [$+2.2$, $+11.0$]) \\
\quad + yes/no check of the answer & 69.0 \; ($-1.5$ [$-5.2$, $+2.2$]) & 75.0 \; ($+6.8$ [$+3.0$, $+10.5$]) \\
\quad + decisive-region crop & 74.5 \; ($+4.0$ [$-0.5$, $+8.5$]) & --- \\
\quad + decisive region marked & 75.8 \; ($+5.2$ [$+1.0$, $+9.8$]) & --- \\
\quad + attribute evidence & --- & 73.2 \; ($+5.0$ [$+0.5$, $+9.5$]) \\
\bottomrule
\end{tabular}
\end{adjustbox}
\end{table*}

\subsection{What the gain is worth at a fairly chosen budget}\label{sec:info-budget}

The comparisons above hold the deferred set fixed at 40\%. Choosing the budget by cross-fitting
(Section~\ref{sec:protocol}) changes the reading. With names only, the hybrid peaks at small budgets (10--20\%) and
declines beyond them, because the VLM is less accurate than the specialist on the additional images it receives.
The ranked hand-off flattens this decline---the VLM no longer overturns as many correct specialist answers---but
raises the peak only for heads that were poor partners with names alone: at their cross-fitted budgets, rank +
probabilities improve over names by $+2.0$ [$+0.9$, $+3.1$] points for label smoothing and $+1.8$ [$+0.5$, $+3.2$]
for focal loss on Aircraft, and by $-0.6$ [$-1.6$, $+0.3$] for ArcFace. The practical value of the richer hand-off
is robustness to over-deferral rather than a higher ceiling. This links back to Figure~\ref{fig:kappa-beta}: the
hand-off acts as a conservative prior. Its value is not that the VLM becomes a better independent recogniser, but
that it reduces harmful deviations from a strong specialist while retaining some complementary competence---for
Gemini~3.1 Pro, $\kappa = 0.40$ with the full hand-off, against $\kappa = \beta = 0$ for a policy that always copies the
specialist.

\paragraph{Additional controls} Training five alternative classifier heads does not change the main conclusion: after the richer hand-off, the hybrid ordering tracks standalone specialist quality. A supervised probe on Qwen3-VL-8B features also exceeds its generative answer on CUB and Cars, consistent with a readout gap, not proof of a unique causal mechanism \cite{he2025finedefics,zhang2024why}. Full results are in Supplementary Sections~S10.8--S10.9.

In summary, information transfer can improve the correction--breakage balance, but the resulting pipeline must still justify its cost against the inexpensive reference.

\section{How to fuse: role decomposition}\label{sec:decomposition}

Rather than choosing one model for the entire input, role decomposition changes the alternative pipeline $V$ in Eq.~\eqref{eq:utility}. We ask whether assigning semantic interpretation, localisation or verification to the model that handles it best improves the correction--breakage balance at a comparable cost.

\subsection{Reasoning segmentation: the VLM interprets, the specialists execute}\label{sec:dec-reasonseg}

ReasonSeg queries describe their target indirectly (``the object used to keep food cold''; median 19 words). All our
pipelines end in the same mask model, SAM~2.1 prompted with a box, so they differ only in how that box is found
(Table~\ref{tab:reasonseg}): Grounding DINO reading the query, SigLIP~2 re-ranking Grounding DINO's boxes, a VLM
rewriting the query into a short noun phrase that Grounding DINO then grounds, the same rewrite produced from the
query text alone without the image, or the VLM returning the box itself.

\begin{table*}[tbp]
\centering
\small
\caption{ReasonSeg validation subset (200 queries) and full test split (779 queries). All pipelines end in SAM~2.1.
Difference to the best cheap pipeline (SigLIP~2 re-ranking) in gIoU points, 95\% paired bootstrap CI. Uncertainty
routing sends the queries with the lowest Grounding DINO score to the VLM box pipeline (budget by cross-fitting, at
most 40\%). The 4k-thinking configuration was run on validation only. VLM cost: spend per 1{,}000 queries, covering
all three cached calls of each configuration (rewrite, text-only rewrite, box); Figure~\ref{fig:frontier} uses the
cost of each call.}
\label{tab:reasonseg}
\begin{adjustbox}{max width=\textwidth}
\begin{tabular}{@{}lccccc@{}}
\toprule
 & \multicolumn{2}{c}{Validation (200)} & \multicolumn{2}{c}{Test (779)} & \\
\cmidrule(lr){2-3}\cmidrule(lr){4-5}
Pipeline & gIoU & vs SigLIP re-rank & gIoU & vs SigLIP re-rank & VLM cost / 1k \\
\midrule
Grounding DINO & 29.6 & $-4.0$ [$-10.6$, $+2.5$] & 23.5 & $-5.8$ [$-8.7$, $-2.9$] & -- \\
SigLIP~2 re-ranking & 33.5 & -- & 29.3 & -- & -- \\
\midrule
Flash: text-only rewrite $\rightarrow$ GDINO & 52.4 & $+18.8$ [$+11.9$, $+25.8$] & 50.3 & $+21.0$ [$+17.6$, $+24.3$] & \multirow{3}{*}{\$1.0--1.4} \\
Flash: image-grounded rewrite $\rightarrow$ GDINO & 57.4 & $+23.8$ [$+17.4$, $+30.2$] & 56.4 & $+27.1$ [$+24.0$, $+30.1$] & \\
Flash: VLM box & 60.1 & $+26.5$ [$+19.9$, $+32.9$] & 59.6 & $+30.4$ [$+27.2$, $+33.2$] & \\
Flash, 4k thinking: VLM box & 58.0 & $+24.4$ [$+17.9$, $+30.7$] & -- & -- & \$4.75 \\
Qwen3-VL-8B: text-only rewrite $\rightarrow$ GDINO & 49.0 & $+15.4$ [$+8.0$, $+22.4$] & 48.9 & $+19.6$ [$+16.3$, $+22.8$] & local \\
Qwen3-VL-8B: image-grounded rewrite $\rightarrow$ GDINO & 57.6 & $+24.1$ [$+17.4$, $+30.8$] & 54.4 & $+25.1$ [$+21.9$, $+28.1$] & local \\
Qwen3-VL-8B: VLM box & 65.5 & $+32.0$ [$+25.8$, $+38.0$] & 63.7 & $+34.4$ [$+31.4$, $+37.2$] & local \\
\midrule
Uncertainty routing to Flash box & 41.2 & $+7.6$ [$+3.5$, $+11.8$] & 40.8 & $+11.5$ [$+9.4$, $+13.6$] & \\
Uncertainty routing to Qwen box & 42.4 & $+8.9$ [$+4.9$, $+12.9$] & 42.1 & $+12.9$ [$+10.6$, $+15.0$] & \\
\bottomrule
\end{tabular}
\end{adjustbox}
\end{table*}

The image-grounded rewrite and VLM box gain 24--34 gIoU points over the re-ranked specialist across the two VLMs and both splits (Table~\ref{tab:reasonseg}). Text-only rewriting recovers 48--71\% of the VLM-box gain, isolating a substantial improvement without visual input. A 0.5B instruction-tuned text model gains only 4.8 [$+1.5$, $+8.0$] gIoU on test, versus 19.6--21.0 for the larger models: shortening alone is insufficient, although this control does not isolate semantic interpretation from lexical choice or instruction following.

The specialist fails (IoU below 0.5) on 70--75\% of test queries in every confidence tercile; the VLM box corrects 46--66\% of these failures and breaks at most 15\% of successes. Detector confidence poorly predicts whether the VLM is better (AUROC 0.47/0.48 on validation/test); query length and form perform similarly poorly. Thus the positive expected gain is not concentrated in the low-confidence subset (Supplementary Section~S10.10).

Because deferral and decomposition call the VLM on different shares of the queries, we also compare them at equal
spend, extending the deferral budget to 100\% and adding a random router (whose expected gain at budget $b$ is
exactly $b$ times the gain of calling the VLM on every query). At every budget from 10\% to 90\%, confidence routing
is no better than random routing, and slightly worse at 40\% (Flash box: $+7.9$ vs $+10.6$ on validation, $+11.5$
vs $+12.1$ on test); the gain grows in proportion to the share of queries the VLM sees. When the cross-fitted budget
may range up to 100\%, it selects 100\% in every fold, for every VLM pipeline and both splits. In other words, the
best ``deferral'' policy here is to defer everything: every query has the semantic sub-problem, so every query should
go through the VLM for that part---a decomposition, not a deferral. The cheapest form of it is the text-only rewrite,
which needs no image tokens and still delivers $+15.4$ to $+21.0$ gIoU across both VLMs and both splits
(Figure~\ref{fig:frontier}).
Thinking does not help (4k thinking: $-2.1$ [$-5.8$, $+1.4$] for Flash boxes).

For context, systems trained or engineered for this benchmark report higher numbers on the full validation split
(e.g.\ 62.2 gIoU for SAM~3 Agent \cite{sam3_2025} with a 7B model and 74.6 with a 72B model, 66.0 for SeGDeP
\cite{segdep2026});
our pipelines are training-free. On the full 779-query test split they reach 59.6 (Flash) and 63.7 (Qwen) gIoU, and
the text-only rewrite recovers 69\% (Flash) and 57\% (Qwen) of the VLM-box gain, in line with validation. We do not claim
state-of-the-art accuracy. The point is the decomposition and what drives it.

\subsection{Described-object grounding: the VLM localises, presence decides who answers}\label{sec:dec-d3}

D$^3$ (Table~\ref{tab:d3}) pairs each image with every description from its scenario group, so most queries describe an object that is
\emph{absent} (two thirds), and 78 of 422 descriptions are negated (``horseman without helmet''). The right answer to
an absent description is no box at all. We report the balanced score: the mean of present-query F1 and absent-query accuracy. For a present query,
predicted boxes are greedily matched one-to-one to ground-truth boxes at IoU $\geq 0.5$. An absent query scores 1
only if no box is returned, and an unreadable answer scores 0. GroundingME (below) uses the same
score. It differs from the official evaluation of both benchmarks, and is used because it is defined per query, as the
correction--breakage accounting requires. Confidence intervals are clustered by image. A policy that always answers ``absent'' scores
exactly 50; the best cheap specialist (SigLIP-scored detector, 55.2) is above it by $+5.2$ [$+2.4$, $+8.1$] points.

\begin{table*}[tbp]
\centering
\small
\caption{D$^3$ (955 queries on 240 images). Balanced score; difference with 95\% bootstrap CI clustered by image.
Role split: the SigLIP-scored detector decides whether anything matches (gate threshold tuned on 40 calibration
images), the VLM supplies the boxes. Uncertainty deferral: the 40\% of queries whose best specialist score is
closest to the specialist's presence threshold go to the VLM (budget chosen by cross-fitting); it calls the VLM on
40\% of the queries; the role split, on the queries its gate passes (39\% for Qwen and Flash-1k, 29\% for Flash
without thinking). Decoupled: a separate yes/no presence answer from the VLM gates its own
no-thinking boxes.}
\label{tab:d3}
\begin{adjustbox}{max width=\textwidth}
\begin{tabular}{@{}lcccc@{}}
\toprule
Pipeline & Balanced & Present & Absent & Difference \\
\midrule
GDINO + SigLIP~2 scoring (specialist) & 55.2 & & & -- \\
\midrule
Qwen3-VL-8B boxes & 61.6 & 76.7 & 46.4 & $+6.3$ [$+0.9$, $+11.8$] vs specialist \\
\quad role split (specialist presence + Qwen boxes) & 68.9 & & & $+7.3$ [$+3.4$, $+11.1$] vs Qwen \\
\quad uncertainty deferral to Qwen, 40\% & 70.1 & & & $+1.2$ [$-0.4$, $+2.9$] vs role split \\
Flash boxes, no thinking & 59.1 & 75.0 & 43.2 & $+3.9$ [$-1.2$, $+9.2$] vs specialist \\
\quad role split (specialist presence + Flash boxes) & 64.6 & & & $+5.5$ [$+1.1$, $+9.7$] vs Flash \\
\quad uncertainty deferral to Flash, 40\% & 68.8 & & & $+4.2$ [$+1.7$, $+6.8$] vs role split \\
\quad decoupled, presence without thinking & 63.8 & 30.7 & 96.8 & $+4.7$ [$-0.6$, $+9.6$] vs Flash \\
\quad decoupled, presence with 1k thinking & 73.1 & 57.3 & 88.9 & $+14.0$ [$+10.2$, $+17.6$] vs Flash \\
Flash boxes, 1k thinking & 75.3 & & 79.0 & $+20.0$ [$+15.3$, $+24.8$] vs specialist \\
\quad role split (specialist presence + Flash-1k boxes) & 71.3 & & & $-3.9$ [$-7.2$, $-0.7$] vs Flash-1k \\
\quad uncertainty deferral to Flash-1k, 40\% & 72.8 & & & $+1.5$ [$-0.1$, $+3.1$] vs role split \\
\bottomrule
\end{tabular}
\end{adjustbox}
\end{table*}

Without thinking, both VLM families find described objects far better than the specialist when they are present
(75--77\% vs 26.5\%) but assert presence when they are not: they reject absent descriptions in only 43--46\% of cases,
against 84\% for the specialist. Splitting the roles accordingly---the cheap specialist decides \emph{whether} the
described object is there, the VLM decides \emph{where}---improves over the VLM alone for both families (Qwen
$+7.3$, Flash $+5.5$), at the cost of the VLM's call alone. The split is a decomposition along the capability
boundary: verification of absence is the specialist's strength, open-vocabulary localisation of a complex
description is the VLM's.

Here, unlike for reasoning segmentation, uncertainty deferral is a strong alternative. The specialist's uncertainty
on D$^3$ is about the presence decision itself---how close its best score is to its threshold---and that is where
its errors are. Deferring the 40\% of queries nearest the threshold to the VLM gains $+14.8$ (Qwen) and $+13.6$
(Flash) over the specialist, against $+13.6$ and $+9.4$ for the role split. At matched cost the two are comparable, with no statistically significant difference:
the split calls the VLM on 39\% of the queries for Qwen and Flash with thinking, where deferring 40\% is $+1.2$ and
$+1.5$ points better (not significant), and on 29\% for Flash without thinking, where deferring 30\% reaches 64.7
against the split's 64.6. Spending more helps deferral, but not beyond 40\% without thinking (Figure~\ref{fig:frontier}).
Both policies send the VLM the
queries on which presence is in doubt; the split additionally trusts the specialist's ``present'' decision and
asks the VLM only for boxes, which is no better. The distinction that matters is therefore not deferral against
decomposition as such, but whether the specialist's uncertainty is about the sub-decision the VLM is better at: on
D$^3$ it is, on ReasonSeg (Section~\ref{sec:dec-reasonseg}) it is not.

The split stops paying when the VLM itself verifies. A 1k-token thinking budget raises Flash's absence rejection from
43\% to 79\% and its balanced score to 75.3; the cheap gate then removes more correct boxes than false ones ($-3.9$).
Section~\ref{sec:budget} returns to this: on D$^3$, reasoning compute buys exactly the verification capability the
specialist was supplying, and the two fusions---cheap role split or paid reasoning---are alternative points on the
same accuracy--cost frontier. Decoupling verification from localisation inside the VLM (a separate yes/no presence
question with thinking, boxes without) recovers most of that gain ($+14.0$) while keeping thinking out of the
localisation step, which for Gemini~2.5 Pro degrades box placement (4k against 128 thinking tokens: $-11.4$
[$-22.9$, $-0.9$] on the 98 queries every model answered; indicative only, given the subset's size).

\paragraph{Replication on GroundingME} GroundingME pairs each image with one long description (median 39
words); 201 of its 1{,}005 descriptions match nothing in the image (``rejection'' items). We use 200 items for
calibration and 805 for evaluation, with the same pipelines, gate and balanced score. The benchmark is beyond the
localisation ability of every model we tested: present targets are found in 24--36\% of cases by the VLMs and in none
by the detector, whose calibration-tuned threshold makes it reject almost everything (balanced 48.0). The trivial policy that always answers ``absent'' scores 50.0, slightly but significantly
above it ($+2.0$ [$+0.6$, $+3.5$]); the detector is the best \emph{non-trivial} cheap specialist, and every fusion below
falls short of both. The VLMs, in turn, almost never reject: Gemini~2.5 Flash without
thinking and Qwen3-VL-8B reject 0\% of the rejection items, Qwen3-VL-8B Thinking also 0\% (200-item subset), and Flash
with 1k thinking 23\%. The role split again improves every VLM by a similar margin---Flash $+13.0$ [$+8.1$,
$+17.9$], Qwen $+12.4$ [$+7.6$, $+17.4$], Flash with thinking $+10.3$ [$+5.8$, $+14.8$]---because the cheap verifier
supplies the rejection the VLMs lack. None of the fusions, however, reaches the detector itself ($-13.8$ to $-21.2$
points), and uncertainty deferral, whose budget is chosen by cross-fitting, selects a 0\% budget: on GroundingME the
best fusion is none. GroundingME thus replicates the direction and size of the role-split gain over the VLM
alone, but not its practical value: when neither model can localise the target, a better division of labour
between them cannot create the missing capability.

\subsection{Geometry: the right decomposition excludes the VLM}\label{sec:dec-depth}

Questions about relative depth and distance look like reasoning problems, but their unresolved part is
geometric. On CV-Bench 3D, Depth Pro answers 99\% of depth-order and 91\% of distance questions with a fixed rule on
its metric depth map; Gemini~2.5 Flash answers 85\% and 81\% without thinking and 91\% and 86\% with a 4k budget.
Qwen3-VL-8B matches the specialist on CV-Bench (98\% and 92\%) but trails it on new depth-order questions built on NYU Depth v2
images, whose questions and marks cannot have been seen in training although the images may have been (points: 90.5\% vs 98.5\%, $-8.0$ [$-12.0$, $-4.5$]; objects: 95.0\% vs 98.0\%). For every
VLM, cross-fitting chooses a 0\% deferral budget (in every fold, except for Qwen on distance: in half of them). Reasoning compute does not close the gap. The capability the task needs is metric geometry, which the specialist supplies directly.

Together these results suggest testing whether the specialist's uncertainty identifies the unresolved operation before choosing between selection and role decomposition.

\section{How much to spend: reasoning budget and accuracy--cost frontiers}\label{sec:budget}

The fourth axis is the VLM's own compute. Test-time reasoning (``thinking'') is often treated as a general-purpose
improvement. In a fusion system it is one more resource to allocate, and it competes with cheaper ways of supplying
the same capability. We varied Gemini~2.5 Flash's thinking budget (0, 1k, 4k and 16k tokens on recognition and
D$^3$; 0 and 4k on the other tasks), and
compared thinking against no thinking within four model families on D$^3$.

\subsection{Task-dependent effects of reasoning in Gemini~2.5 Flash}\label{sec:budget-tasks}

\begin{table*}[tbp]
\centering
\small
\caption{Effect of a thinking budget for Gemini~2.5 Flash, by task (same items with and without thinking). Cost:
VLM spend per 1{,}000 inputs without $\rightarrow$ with thinking. For reasoning segmentation the cost covers all three
cached calls per query (rewrite, text-only rewrite, box); Figure~\ref{fig:frontier} uses the cost of each call,
from exact token counts of its prompt and answer.}
\label{tab:budget}
\begin{adjustbox}{max width=\textwidth}
\begin{tabular}{@{}llccc@{}}
\toprule
Task (capability) & Metric & No thinking & With thinking & Cost / 1k \\
\midrule
Recognition, Aircraft (10\% deferred) & hybrid gain vs specialist & $+1.5$ & $+1.3$ to $+1.7$ (1k--16k) & \$0.06 $\rightarrow$ \$0.21--0.36 \\
Recognition, CUB (10\% deferred) & hybrid gain vs specialist & $-0.6$ & $-0.6$ to $-0.8$ & \$0.04 $\rightarrow$ \$0.23--0.32 \\
Reasoning segmentation & gIoU (VLM box) & 60.1 & 58.0 (4k) & \$1.38 $\rightarrow$ \$4.75 \\
Object existence (POPE) & accuracy & 87.7 & 86.6 (4k) & \$0.46 $\rightarrow$ \$1.37 \\
Depth order (CV-Bench) & accuracy & 85 & 91 (4k) & \$0.55 $\rightarrow$ \$1.36 \\
Distance (CV-Bench) & accuracy & 81 & 86 (4k) & \$0.67 $\rightarrow$ \$2.45 \\
Described objects (D$^3$) & balanced score & 59.1 & 75.3 / 72.6 / 73.8 (1k / 4k / 16k) & \$0.62 $\rightarrow$ \$1.14--1.47 \\
\bottomrule
\end{tabular}
\end{adjustbox}
\end{table*}

Table~\ref{tab:budget} separates three regimes.

\paragraph{Fine-grained recognition} Thinking does not help: the hybrid gains move by at most 0.2 points at the
10\% budget of Table~\ref{tab:budget} and by at most 0.3 at the cross-fitted budget; at larger fixed budgets thinking
adds at most 0.4 points and can lose up to 1.5 (CUB, 4k tokens, 40\%). The paired contrast between 4k tokens and no
thinking on the deferred images is not significant on either dataset, and the selected budget stays the same. On the deferred Aircraft
images, moving from no thinking to 16k tokens turns 34 wrong answers right and 37 right answers wrong, and the model
thinks longer on the images it gets wrong (1{,}566 tokens on average) than on those it gets right (733). Additional
reasoning changes many predictions without a measurable net improvement.

\paragraph{Existence and segmentation} Thinking is flat or slightly harmful, in line with reports that longer reasoning
can reduce visual grounding \cite{xu2025morethinking}.

\paragraph{Metric geometry} Thinking adds a few points (depth order 85 $\rightarrow$ 91, distance 81 $\rightarrow$ 86;
$+6$ [$-2$, $+14$] and $+5$ [$-1$, $+11$]). On 100 questions per task this is no statistically reliable improvement,
though the intervals leave room for a real one. The VLM stays below the specialist (99 and 91), so the cheapest way to
supply the capability remains the depth model.

\paragraph{Compositional verification} This is the one task where reasoning changes the conclusion for Flash. On D$^3$, a
1k-token budget lifts Flash from 59.1 to 75.3 (absent-description rejection 43 $\rightarrow$ 79\%), and larger budgets add
nothing: the benefit is a step, not a slope. What the budget buys is the same capability the cheap specialist
supplied in the role split of Section~\ref{sec:dec-d3}---rejecting descriptions that do not match---and the two are
alternative points on one frontier (Figure~\ref{fig:frontier}; VLM spend only here, the specialist adds \$0.29 per
1{,}000 to the first two): the role split reaches 64.6 calling the no-thinking VLM on 29\% of the queries (\$0.18 per
1{,}000), uncertainty deferral 64.7 at the same spend and 68.8 at 40\% (\$0.25), thinking
on every query 75.3 at \$1.14, and deferring 70--80\% of the queries to the thinking VLM 76.3 at about \$0.85.

\subsection{Do reasoning gains generalise across VLMs?}\label{sec:budget-models}
The D$^3$ result above is for one model. On the 98 D$^3$ queries shared by all models, thinking improves Flash ($+23.1$ [$+13.6$, $+32.9$]), is not significant for Qwen ($+4.0$ [$-5.0$, $+13.8$]), and harms Gemini~2.5 Pro ($-11.4$ [$-22.9$, $-0.9$]) through localisation loss. The benefit for compositional verification is therefore model-dependent, and the gain
from verification can be erased by breakage elsewhere in the pipeline. Separating presence and box prediction is a useful control (Table~\ref{tab:d3}, Supplementary Section~S10.11).

\subsection{Accuracy--cost frontiers}\label{sec:budget-frontier}

\begin{figure*}[tbp]
\centering
\includegraphics[width=\textwidth]{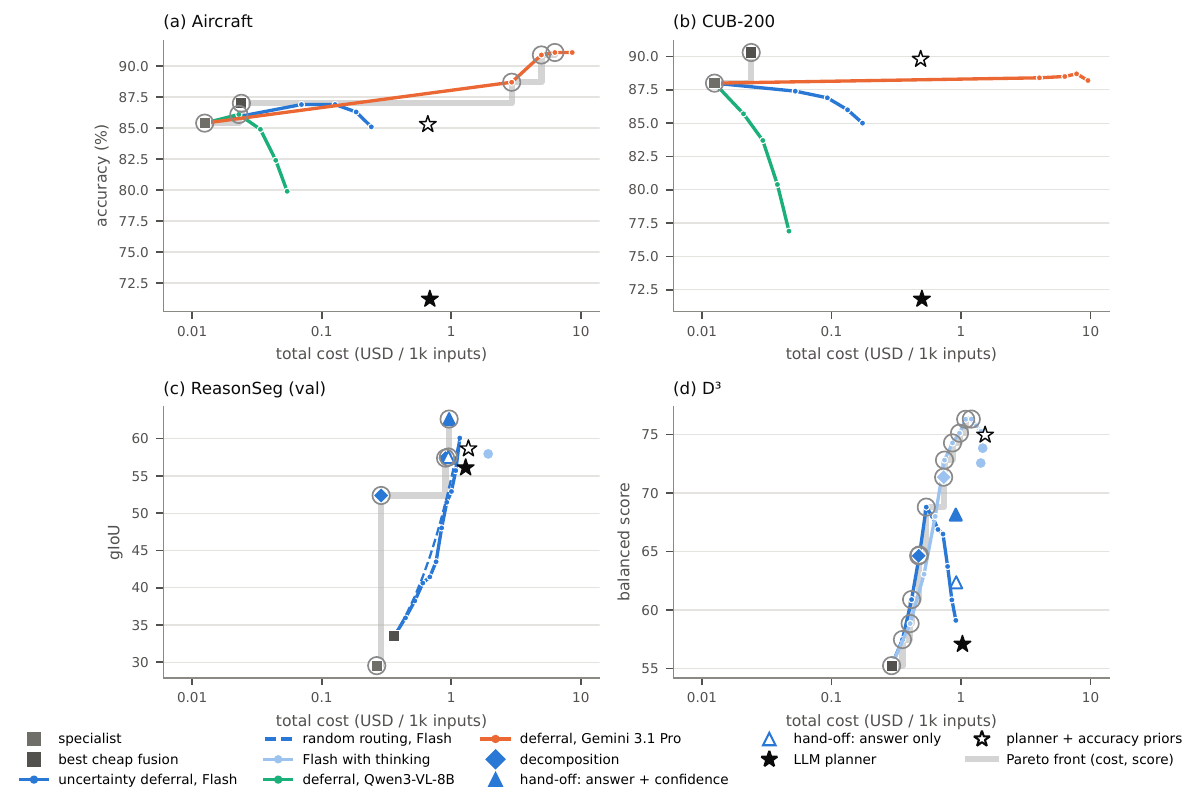}
\caption{Accuracy--cost frontiers. Total cost per 1{,}000 inputs (log scale): the VLM at list prices from logged
tokens, plus the specialists' measured GPU time on one L4 at \$0.85 per hour (Table~\ref{tab:compute}), charged stage
by stage along each policy's path (a VLM box goes to SAM only; a rewritten query to Grounding DINO and SAM). Lines: deferral of the specialist's least-confident inputs at
increasing budgets (recognition: 0--40\%; ReasonSeg and D$^3$: 0--100\%), and, for ReasonSeg, random routing at the
same budgets. Qwen3-VL-8B's GPU time is converted at the on-demand price of the L4 it ran on (\$0.85/h). ReasonSeg
costs per call use exact token counts of each prompt and answer; the image tokens are the remainder of the logged
input, shared by the two image calls (the same image is sent twice). Grey line and rings: the Pareto front (no other
plotted point is both cheaper and better). The planner's cost includes its own call and the pipelines it
chose; open star: the planner told each pipeline's measured accuracy. Diamonds: query rewrite (ReasonSeg,
text-only and image-grounded) and role split (D$^3$). Triangles: Flash on every input, told the specialist's answer
(open) or its answer and confidence (filled; Section~\ref{sec:info-tasks}), at the cost of the specialist plus the
VLM call; ReasonSeg scores from the recomputed run (Supplementary Table~S6).}
\label{fig:frontier}
\end{figure*}

Placed on one accuracy--cost plane per task (Figure~\ref{fig:frontier}), the fusion policies order themselves by the
capability they supply rather than by how much they spend. For recognition the frontier is formed by the cheap
fusion (two encoders, about \$0.02 per 1{,}000 images): on CUB no VLM point reaches it, and on Aircraft only
Gemini~3.1 Pro deferral rises above it, gaining up to $+4.0$ points over the cheap fusion at budgets of 20--30\% for
\$5--6.3 per 1{,}000 images, about 250--300 times the cost of the cheap fusion; the best Flash deferral stays below it. Which of the two
to deploy depends on the cost weight $\lambda$: at most budgets the cheap fusion, where errors are costly enough, Pro
deferral. Deferral to Qwen3-VL-8B costs little and
loses accuracy at every budget beyond 10\%. For reasoning segmentation the specialist pipelines are not cheap (\$0.27
and \$0.36 per 1{,}000 queries), and decomposition sets the frontier: the text-only rewrite followed by the detector
and SAM reaches 52.4 gIoU for about \$0.30, less than the re-ranked specialist pipeline it replaces (33.5 gIoU), and
the image-grounded rewrite and the VLM box reach 57--60 gIoU for \$0.8--0.9. Uncertainty deferral and random routing
rise together from the specialist towards the VLM box, but each deferral point also pays for the specialist pipeline
that supplies the confidence, so it stays to the right of the decompositions. Adding a 4k thinking budget more than
doubles the cost of the VLM box (\$1.9) and lowers gIoU, so it is dominated. For described-object grounding, where the specialist costs
\$0.29 per 1{,}000 queries, the frontier runs through uncertainty deferral: without thinking it peaks at 68.8 (40\%
of queries, \$0.54), while the role split (64.6 at \$0.47) matches deferral at its own spend. With a 1k thinking
budget, deferring 70--80\% of the queries reaches 76.3 for \$1.08--1.20, about the cost of calling the thinking VLM on
every query (75.3, \$1.14), and larger thinking budgets are dominated. The hand-offs of Section~\ref{sec:info-tasks}
sit differently on the two tasks. On ReasonSeg, the detector's box with its score (62.6 gIoU for \$0.96, specialist
and SAM included) is the most accurate point and extends the front beyond the VLM box (\$0.80); by point estimate
only, since its gain over the VLM box alone is not significant ($+2.8$ [$-1.5$, $+7.1$]; over the box without the score,
$+5.1$ [$+1.7$, $+8.7$]). On D$^3$, the answer with its probability (68.2 for \$0.91) beats both models alone but is
dominated: it calls the VLM on every query, and uncertainty deferral reaches the same score for \$0.54. The two cases
separate an accuracy gain from practical utility: fusion that beats both models can still be the wrong policy at a
given budget. Combining the hand-off with deferral, i.e.\ handing over the answer only on the
deferred queries, was not run. The zero-shot planner lies well inside the
frontier on all four tasks: it pays for its own call (\$0.4--0.7 per 1{,}000 inputs) and then often picks the wrong
pipeline. Told the pipelines' measured accuracies, it moves close to the best fixed pipeline at about that pipeline's
cost plus its own call, but not beyond it.

Figure~\ref{fig:frontier} compares complete pipelines, so the relevant utility is $J_\lambda$ of
Eq.~\eqref{eq:pipeline-utility}; for deferral policies sharing a specialist, maximising it is equivalent to maximising
$U_\lambda$ of Eq.~\eqref{eq:utility}. For any cost weight $\lambda>0$ the plotted policy that maximises $J_\lambda$
lies on these fronts (at $\lambda=0$, the cheapest of the maximisers does). Figure~\ref{fig:frontier} therefore
contains the preferred plotted policy for every cost weight. The converse does not hold: a front point in a
non-convex part of the front maximises $J_\lambda$ for no $\lambda$, yet may suit a hard budget. The multi-expert
router of Section~\ref{sec:sel-learned} subtracts a fixed price per VLM call from the VLM's predicted accuracy. This
price plays the role of $\lambda c$ only when every call costs the same, so that cost is counted in calls rather than
dollars. It is swept to trace the call rate.

\paragraph{Sensitivity to prices} Across the six evaluated price settings, the recognition and D$^3$ fronts are unchanged, and ReasonSeg changes only at five times API prices. This conclusion is limited to the tested range (Supplementary Section~S5 and Table~S3).

The observed frontier, rather than the highest score alone, determines the candidate policies for a given deployment budget.

\section{Cross-task synthesis: what fusion corrects and breaks}\label{sec:item-level}
The four axes are comparable through Eq.~\eqref{eq:fixbreak}. For each selected policy we count the inputs corrected and broken relative to the policy it replaces, using a score or IoU threshold of 0.5 for the counts on continuous tasks; continuous gain/loss masses retain the original metric weights (Table~\ref{tab:casebook}). McNemar tests apply to independent images. Image-level permutation tests are used for D$^3$ and POPE. These are diagnostic comparisons of selected policies, not simultaneous tests of all alternatives.

\begin{table*}[tbp]
\centering
\small
\caption{Selected policy comparisons: inputs fixed and broken by each policy against the policy it replaces (same items;
cached per-item outputs, same subsets and thresholds as the main tables). Before/after: accuracy or share
of items at IoU / score $\ge 0.5$ (\%). $p$: exact McNemar test, or ($^\dagger$) an image-level sign-flip
permutation test where several items share an image (D$^3$: 240 images; POPE: 458). Gain / loss mass: the
continuous version of fixed / broken (Eq.~\eqref{eq:fixbreak}) on the raw IoU or per-query score, in points,
weighted as the task metric (D$^3$: balanced weights), so that gain $-$ loss equals the metric difference
(D$^3$ rows: the balanced-score gains of Table~\ref{tab:d3}; ReasonSeg: the gIoU gain). $\Delta$ metric: the change in
the primary task metric, from unrounded results. On ReasonSeg and D$^3$ it differs from the change in the thresholded
share (after $-$ before).}
\label{tab:casebook}
\begin{adjustbox}{max width=\textwidth}
\begin{tabular}{@{}lllrrrrrlll@{}}
\toprule
Task & Before $\rightarrow$ after & Count criterion & $n$ & Before & After & Fixed & Broken & $p$ & Gain / loss mass & $\Delta$ metric \\
\midrule
Fine-grained recognition (CUB-200) & SigLIP~2 $\rightarrow$ + DINOv3 features (joint probe) & accuracy & 1000 & 88.0 & 90.3 & 33 & 10 & 0.0006 & --- & $+2.3$ acc. \\
Text-defined products (FineGrainOCR) & SigLIP~2 $\rightarrow$ + OCR text probe & accuracy & 1000 & 83.2 & 87.6 & 52 & 8 & $<10^{-8}$ & --- & $+4.4$ acc. \\
Geometry (CV-Bench distance) & Flash, 4k thinking $\rightarrow$ Depth Pro & accuracy & 100 & 86.0 & 91.0 & 7 & 2 & 0.18 & --- & $+5.0$ acc. \\
Reasoning segmentation (ReasonSeg test) & re-ranked detector $\rightarrow$ text-only rewrite & IoU $\ge 0.5$ & 779 & 27.5 & 51.9 & 250 & 60 & $<10^{-27}$ & $+28.5$ / $-7.5$ & $+21.0$ gIoU \\
Described objects (D$^3$) & specialist $\rightarrow$ defer 40\% to Qwen & score $\ge 0.5$ & 955 & 67.3 & 75.0 & 125 & 52 & $<10^{-4}$$^\dagger$ & $+19.6$ / $-4.7$ & $+14.9$ balanced \\
Object existence (POPE) & SigLIP~2 $\rightarrow$ Gemini~2.5 Flash & accuracy & 1000 & 76.8 & 87.7 & 171 & 62 & $<10^{-4}$$^\dagger$ & --- & $+10.9$ acc. \\
Hand-off (CUB-200, Qwen3-VL-8B) & names $\rightarrow$ + probabilities & accuracy & 400 & 42.0 & 70.5 & 145 & 31 & $<10^{-18}$ & --- & $+28.5$ acc. \\
Reasoning budget (D$^3$) & Flash, no thinking $\rightarrow$ 1k budget & score $\ge 0.5$ & 955 & 54.5 & 78.3 & 257 & 29 & $<10^{-4}$$^\dagger$ & $+21.3$ / $-5.2$ & $+16.2$ balanced \\
Boundary: recognition (Cars, SigLIP~2 at 96.6\%) & SigLIP~2 $\rightarrow$ + DINOv3 features (joint probe) & accuracy & 1000 & 96.6 & 95.9 & 3 & 10 & 0.09 & --- & $-0.7$ acc. \\
\bottomrule
\end{tabular}
\end{adjustbox}
\end{table*}

\begin{figure*}[tbp]
\centering
\includegraphics[width=0.92\textwidth]{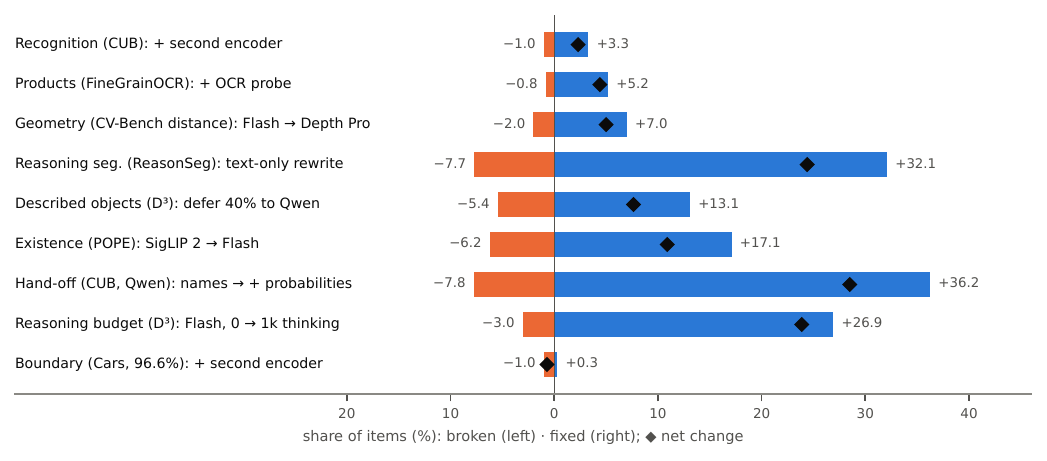}
\caption{Fixed and broken items of each selected policy against the policy it replaces, as a share of the items
of Table~\ref{tab:casebook} (blue: fixed; orange: broken; diamond: net change). The last row is the boundary case,
where a second encoder on an already saturated specialist breaks more than it fixes.}
\label{fig:casebook-bars}
\end{figure*}

Figure~\ref{fig:casebook-bars} shows that positive net gain does not imply an absence of losses. ReasonSeg rewriting fixes 250 queries and breaks 60, and the D$^3$ 1k budget fixes 257 and breaks 29. At the other extreme, fusing a second encoder on saturated Cars fixes 3 and breaks 10. For distance, Depth Pro fixes 7 and breaks 2 relative to thinking Flash ($p=0.18$); its advantage rests chiefly on cost. Supplementary Figure~S1 shows real cases selected in a seed-0 random order, including failures, and Section~S10.12 gives additional interpretation. These contrasts motivate evaluating both gain and loss, not accuracy alone.

\section{Conditional guidelines}\label{sec:guidelines}
\begin{figure*}[tbp]
\centering
\includegraphics[width=0.78\textwidth]{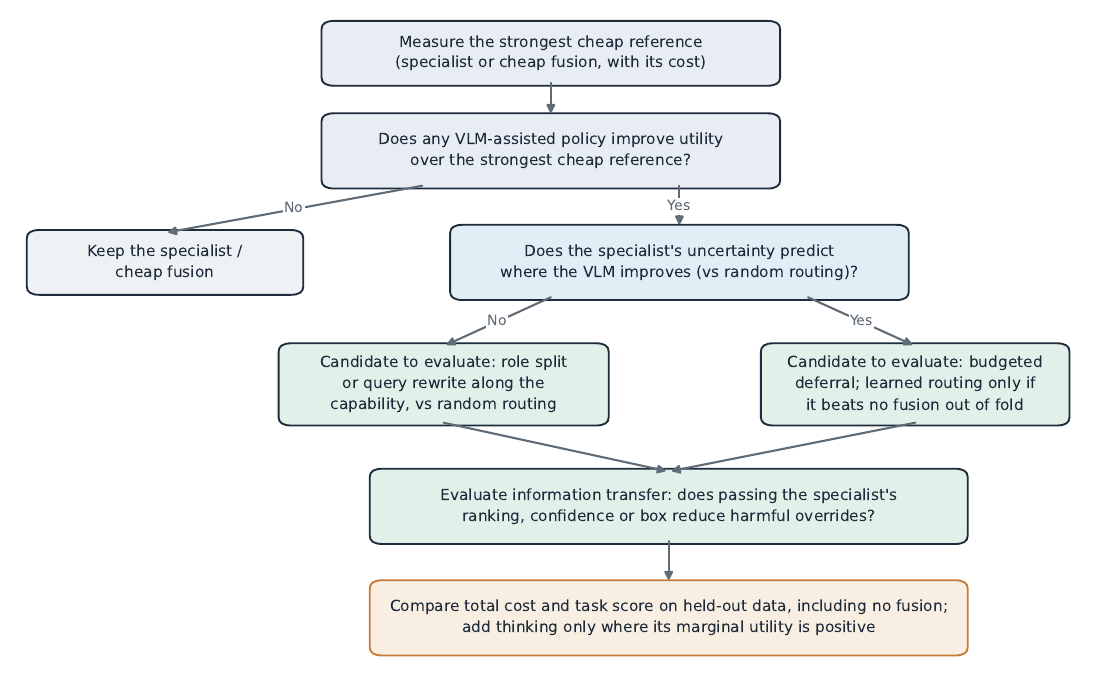}
\caption{An empirical procedure for choosing a specialist--VLM fusion, derived from the study: measure the strongest
cheap reference, check whether any VLM-assisted policy improves utility over it, and test whether the specialist's
uncertainty predicts where the VLM helps (against random routing). The answer suggests which candidates to evaluate
first, role decomposition or budgeted deferral, not which will work. For either, test whether transferring the
specialist's evidence reduces harmful overrides, then compare total cost and score on held-out data, including no
fusion, and add thinking only where its measured benefit justifies the cost. A diagnostic workflow, not a validated
algorithm.}
\label{fig:decision}
\end{figure*}

The study supports four measurable principles rather than a universal architecture. They follow from Eq.~\eqref{eq:utility} and the diagnostic workflow in Figure~\ref{fig:decision}.

\begin{enumerate}
\item \textbf{Select for utility, not difficulty.} Measure the strongest inexpensive reference first, then estimate corrections and harmful overrides on held-out inputs. Compare confidence gating with random routing, learned selection and no fusion, and do not substitute an LLM planner for measured per-task accuracy. If the measured utility peaks at zero calls, retain the cheap reference.
\item \textbf{Transfer information that improves the balance.} In recognition, test ranked candidates and confidence before adding richer evidence, and monitor both $\kappa$ and $\beta$. Copying a specialist is not sufficient justification for VLM use. For spatial tasks, evaluate prediction-only and confidence-assisted variants separately. The usefulness of confidence depends on its meaning and the task.
\item \textbf{Decompose when the gate cannot identify the relevant subproblem.} ReasonSeg benefits from query interpretation on every input, including a cheap text-only rewrite. On D$^3$, confidence-guided deferral and role splitting have comparable performance at matched cost. Prefer the specialist where it solves the operation directly, as a depth model does for metric geometry. If neither model can localise the target, a VLM-assisted pipeline need not help either.
\item \textbf{Allocate reasoning by marginal gain and cost.} Verify that thinking improves the unresolved operation without degrading others. The clearest benefit here is compositional verification with Gemini~2.5 Flash, and it did not generalise across VLMs. More tokens are not a universal advantage. Choose a measured Pareto point suited to the operating budget, rather than the highest score alone.
\end{enumerate}
Extended task-specific examples and caveats are in Supplementary Section~S10.13.

\section{Limitations and conclusion}\label{sec:conclusion}

\paragraph{Limitations} Most VLM results come from closed models whose versions change. We log model identifiers
and query dates and release all cached outputs (see Data and code availability), and we replicate the key findings with an
open model (Qwen3-VL-8B: the hand-off breakdown, the role split on D$^3$ and GroundingME, reasoning segmentation).
Some cells are small (100--200 items for geometry and the ReasonSeg validation subset, 98 queries for the cross-family
comparison of thinking) and their intervals are correspondingly wide. Information transfer beyond recognition was
checked with one VLM (Gemini~2.5 Flash) and one prompt per configuration, and its no-hand-off baseline was run
weeks before the hand-off configurations: the contrasts with it are not contemporaneous, so a drift of the closed
model cannot be excluded (the comparison of the two hand-offs, C $-$ B, is). Likewise, the recognition runs of
Gemini~3.1 Pro and Gemini~2.5 Flash were extended on 29 November 2026 to images beyond those answered in October;
the endpoints, prompts and settings are identical, but a drift between the two dates cannot be excluded. Our learned and planner baselines are simple:
the planner is not trained on pipeline outcomes (only, in one variant, told their measured accuracies), and full
agentic tool-use systems are outside the scope. The evaluations use established public benchmarks and one derived set (new depth-order questions on NYU Depth v2
images), and contamination
cannot be excluded: the closed VLMs, and possibly the open ones, may have seen CUB, Cars, Aircraft, POPE, ReasonSeg
or D$^3$ images or their annotations during training. Our comparisons concern how pipelines behave relative to each
other, not absolute zero-shot generalisation, and contamination could affect the VLMs and the specialists differently through their pre-training, in a
direction we cannot determine. The NYU Depth v2 questions are new
but their images are not, so they reduce this risk only partly, and for only part of the study. We do not evaluate in-domain
industrial data. Several
recognition benchmarks are near saturation for strong encoders, which
limits what any fusion can add there---a result in itself (Section~\ref{sec:sel-why}), but one that bounds the
recognition part of the study.

\paragraph{Model evolution} The model rankings may change as VLMs improve, but the quantities used to evaluate fusion need not. The released scripts allow the same tests on future versions. Supplementary Section~S10.14 states the model-evolution hypotheses.

\paragraph{Future work} A promising direction is to apply the fusion principles studied here to compound
perception tasks, such as automatic 3D object annotation, in which semantic grounding, instance segmentation,
geometric estimation and verification must operate jointly. Such applications are a natural setting for testing
whether the benefits of specialist--VLM collaboration observed here for individual capabilities carry over to unified
perception pipelines, and whether the correction--breakage trade-off and the choice between deferral and
decomposition can be managed stage by stage.

\paragraph{Conclusion} Specialist difficulty is not sufficient to determine fusion utility. Our correction--breakage decomposition explains why complementary errors need not yield an effective cascade: the tested gates leave oracle gains unexploited, and VLMs can lose more correct specialist answers than they fix. Where a VLM does bring the missing competence, as Gemini~3.1 Pro does on aircraft recognition, the same accounting shows why deferral then pays. Information transfer changes this balance primarily by preserving correct decisions. Role decomposition and reasoning change the assisted pipeline itself, and their practical value depends on which operation improves and how much it costs. Across the six capability types and five VLMs, the evidence supports evaluating heterogeneous fusion against strong inexpensive alternatives using conditional competence, breakage and measured cost, rather than treating an expensive model as a universally better second opinion.

\section*{Data and code availability}
All cached model outputs (every VLM answer with its token counts, every specialist output), the frozen result tables
and the scripts that reproduce every number of this article and its supplementary material are available
in a public GitHub repository\footnote{\url{https://github.com/vmiclea/difficulty-is-not-capability}} and archived
on Zenodo\footnote{\url{https://doi.org/10.5281/zenodo.24841700}}. The benchmarks are public and are identified in Table~\ref{tab:setup}; the new NYU Depth v2
depth-order questions are released with the outputs. The recognition results are regenerated from the cached outputs
alone; the other tasks and the figures additionally need the public benchmarks, and the designed figures are
regenerated in their data versions. The supplementary material is provided as an ancillary file
of this arXiv record.

\section*{Acknowledgements}
This work is supported by the project ``Romanian Hub for Artificial Intelligence -- HRIA'', Smart Growth,
Digitization and Financial Instruments Program, MySMIS no.~351416. Generative AI tools assisted with software, analysis
scripts and editing; the authors reviewed all content and take full responsibility for it.

\bibliographystyle{elsarticle-num}
\bibliography{references}
\end{document}